\pdfoutput=1
\documentclass[10pt]{article} %
\usepackage[preprint]{tmlr}

\usepackage{amsmath,amsfonts,bm}

\def\eqref#1{equation~\ref{#1}}
\def\Eqref#1{Equation~\ref{#1}}
\def\plaineqref#1{\ref{#1}}

\def\1{\bm{1}}

\def\ry{{\textnormal{y}}}

\def\rva{{\mathbf{a}}}
\def\rvb{{\mathbf{b}}}

\def\rvx{{\mathbf{x}}}

\def\mX{{\bm{X}}}
\def\mY{{\bm{Y}}}

\DeclareMathAlphabet{\mathsfit}{\encodingdefault}{\sfdefault}{m}{sl}
\SetMathAlphabet{\mathsfit}{bold}{\encodingdefault}{\sfdefault}{bx}{n}

\def\gG{{\mathcal{G}}}

\def\gV{{\mathcal{V}}}

\def\sM{{\mathbb{M}}}

\usepackage{amssymb}
\usepackage{graphicx}
\usepackage{capt-of}
\usepackage{booktabs}
\graphicspath{{content/figures/}}

\usepackage{hyperref}
\usepackage{url}

\title{Nothing to Attend To: Redundancy, Not Synergy,\\
in Multimodal Molecular Property Prediction}

\author{\name Abrar Zahin Raihan$^{*}$ \email raihanzahin95@gmail.com \\
      \addr Bangladesh University of Engineering and Technology
      \AND
      \name Aurchi Chowdhury$^{*}$ \email aurchichowdhury07@gmail.com \\
      \addr Bangladesh University of Engineering and Technology
      \AND
      \name Md Toki Tahmid$^{\dagger}$ \email mt3204@princeton.edu \\
      \addr Princeton University
      \AND
      \name Tanjeem Azwad Zaman$^{\dagger}$ \email tzaman@andrew.cmu.edu \\
      \addr Carnegie Mellon University
      \AND
      \name Sanjida Islam Era \email era.sanjidaislam@gmail.com \\
      \addr Independent Researcher
      \AND
      \name M Saifur Rahman \email mrahman@cse.buet.ac.bd \\
      \addr Bangladesh University of Engineering and Technology}

\begin{document}

\maketitle
{\renewcommand{\thefootnote}{\fnsymbol{footnote}}%
\footnotetext[1]{Joint first authors.}%
\footnotetext[2]{Joint third authors.}}

\begin{abstract}
Multimodal molecular property predictors typically assume that different views of a molecule
carry complementary information, and that exploiting it requires a fusion mechanism that models
interactions between modalities. We test both assumptions for frozen encoders combined by late
fusion: a pretrained chemical language model and two graph autoencoders, evaluated on all eleven
MoleculeNet benchmarks over twenty seeds, each with its own scaffold split, using paired
significance tests. Adding the graph encoders to the language model changes ROC-AUC by $+0.006$ on average, with
significant gains on three datasets and significant losses on three. Cross-modal attention is the
best fusion variant on none of the eleven, and neither a transformer fusion head nor a
parameter-matched concatenation baseline changes this; both results hold when the language model
is replaced by Morgan fingerprints. Linear
probes show that the language model recovers the chemical properties encoded by the graph
encoders, including topological ones. Partial information decomposition, with nonlinear estimators
that recover planted synergy, finds little synergy between the modalities, the very quantity
cross-modal attention is designed to exploit. We derive a criterion for the value of a modality: the
conditional information it adds to the modalities already present. Estimated on training data
alone, it predicts realised fusion gains across 18 modality additions (for example, graph encoders
added to the language model) and three fusion heads
(Spearman $\rho\approx0.5$), better than the information the modality carries on its own.
Three-dimensional geometry illustrates the criterion: it improves solvation prediction but degrades
binding prediction, where it adds no usable information.
\end{abstract}

\section{Introduction}

\begin{figure}[t]
\centering
\includegraphics[width=\textwidth]{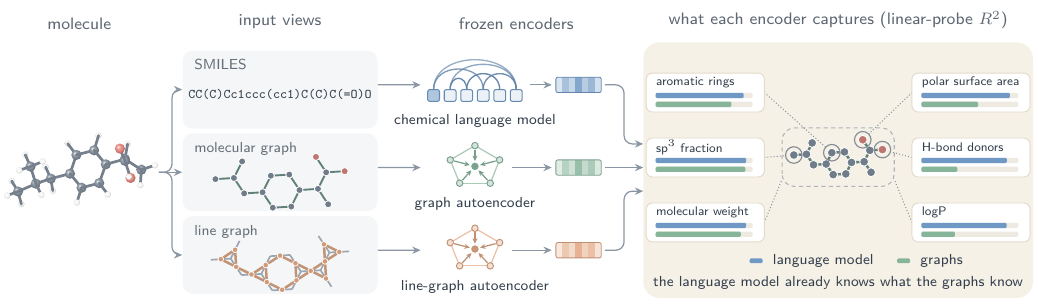}
\caption{Frozen encoders read three views of a molecule, and the language model already
encodes what the graph encoders encode. Left: a chemical language model \citep{chemberta} and two
graph autoencoders (molecular graph, line graph) are pretrained, frozen and fused late. Right: linear-probe $R^2$ for six
properties (mean over the 11 datasets; graphs: the better graph encoder;
Section~\ref{sec:mech1}).}\label{fig:overview}
\end{figure}

A molecule can be written as a string, drawn as a graph, or placed in space, and a common
intuition in molecular property prediction is that a model should see more than one of these views.
If the views carry complementary information, a multimodal model should beat the best unimodal one.
Much of the literature goes further and argues that exploiting this complementarity requires a
fusion mechanism that models interactions \emph{between} modalities, rather than placing them side
by side. Both assumptions are rarely tested directly: the effects in question are a few
thousandths of ROC-AUC, the same size as the variation between the three to five random restarts
customary in this literature, so a real gain cannot be told apart from a favourable initialisation.

Here a \emph{modality} is the representation that one encoder produces from one input view: a
SMILES string \citep{weininger1988smiles}, the molecular graph, the line graph of its bonds, or a 3D conformer. A SMILES string
and a molecular graph determine each other, so as raw inputs they carry the same information, but
encoders with different inductive biases, trained on finite data, may still extract different
task-relevant features. Whether they do is a question about learned representations, and it is the
question we test.

We test both assumptions in a deliberately simple setting. A chemical language model and two
graph autoencoders, one over the molecular graph and one over its line graph, are pretrained and
then frozen, and their representations are combined by late fusion: concatenation, modality
dropout, or cross-modal attention, each followed by a multilayer perceptron (MLP) head (Figure~\ref{fig:overview}). We keep every component basic: the graph encoders are graph convolutional (GCN) autoencoders, a standard and widely used
way to learn molecular graph representations. Our question is therefore whether graph structure
learned by such basic encoders adds to a chemical language model, and redundancy, if we find it,
cannot be attributed to an elaborate encoder or fusion mechanism (Section~\ref{sec:system}). Whether
more expressive or pretrained graph encoders behave differently is a separate question that we leave
open.

\begin{figure}[t]
\centering\includegraphics[width=0.7\textwidth]{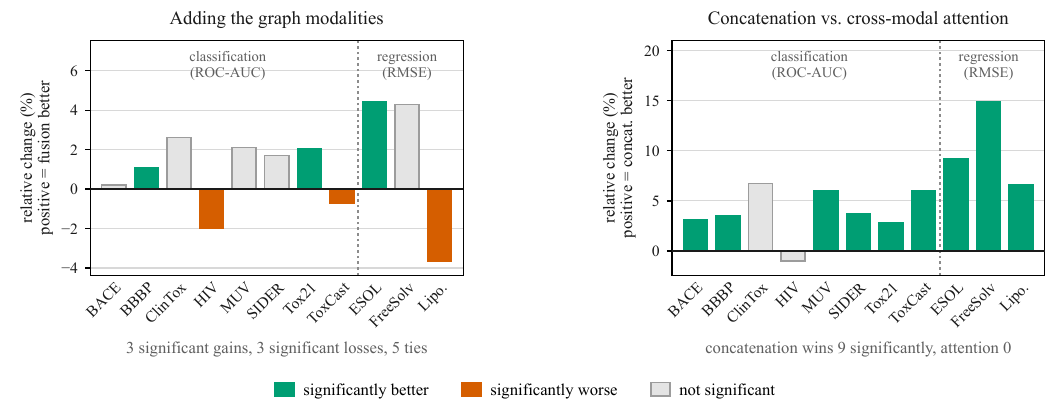}
\caption{Adding graph modalities has no consistent effect, and attention never beats
concatenation. Paired per-dataset differences over 20 seeds, each with its own scaffold split
(Wilcoxon signed-rank test with Holm correction; \citealt{wilcoxon1945,holm1979}). \textbf{Left:} language model plus both graph autoencoders against the language model alone.
\textbf{Right:} concatenation against cross-modal attention. Relative changes put ROC-AUC and RMSE on
one axis.}
\label{fig:teaser}
\end{figure}

Across all eleven MoleculeNet benchmarks and twenty seeds, each with its own scaffold split, adding
both graph modalities changes ROC-AUC by $+0.006$ on average, and the sign is unstable: fusion
significantly helps on three datasets, significantly hurts on three, and has no significant effect
on five. Cross-modal attention is the best variant on \emph{none} of the eleven
(Figure~\ref{fig:teaser}), and neither a transformer fusion head nor a concatenation head of the
same parameter count changes this (Section~\ref{sec:support}).

The choice of language model does not explain these results: they hold when it is replaced by Morgan
fingerprints (Section~\ref{sec:generalise}). Instead, the modalities largely carry the same
task-relevant information. Linear probes show that the language model recovers every chemical
property we test at least as well as either graph encoder, including topological ones. Partial
information decomposition, with nonlinear estimators that recover planted synergy, finds almost no
synergistic label information, which leaves cross-modal attention little to exploit. FreeSolv is
the one dataset on which the graphs add substantial information, and that information is unique
rather than synergistic.

This suggests a criterion: a modality is useful in proportion to the task-relevant information it
adds to the modalities already present. Because it can be computed before any fusion head is
trained, we test it as a prediction. Estimated by cross-validation on training data alone, it ranks
the realised gains of 18 modality additions, across eleven benchmarks and three fusion heads, with a
Spearman rank correlation of $\rho=0.44$--$0.51$ \citep{spearman1904}, significantly better than the information the added modality carries
on its own. Three-dimensional geometry, which the graph does not determine,
illustrates the criterion: it improves solvation prediction and \emph{degrades} binding prediction,
where it adds no usable information.

\paragraph{Contributions.}
For frozen encoders combined by late fusion:
\textbf{(1)} A twenty-seed evaluation on eleven benchmarks, with paired tests, showing that graph
modalities add no consistent gain to a chemical language model and that cross-modal attention is
never the best fusion variant (Sections~\ref{sec:fusion} and~\ref{sec:support}).
\textbf{(2)} A mechanism: the language model already represents what the graph encoders
represent, and the label information is redundant rather than synergistic
(Sections~\ref{sec:mech1} and~\ref{sec:mech2}).
\textbf{(3)} A criterion for the value of a modality: the conditional information
$I(\rvb;\ry\mid\rva)=U_{\rvb}+S$ that a candidate modality $\rvb$ adds about the target $\ry$ to the
modalities $\rva$ already present, that is, its unique information $U_{\rvb}$ plus synergy $S$.
Estimated on training data alone, it \emph{predicts} realised fusion gains
(Section~\ref{sec:predict}).
\textbf{(4)} Evidence that the result does not depend on the choice of language model: it holds
when the language model is replaced by Morgan fingerprints.

\section{Related Work}

\paragraph{Multimodal molecular models.}
Molecular representations are learned by chemical language models over SMILES
\citep{chemberta,molformer}, pretrained graph neural networks \citep{hu2020pretraining} and
geometry-aware models \citep{gem,liu2022graphmvp,unimol}. Molecular property predictors increasingly combine several views of a molecule (SMILES strings,
molecular graphs, and sometimes 3D geometry) on the premise that the views are complementary, and
many use fusion mechanisms that model interactions between modalities, such as cross-attention \citep{mcmpp}, expert routing over
several representations \citep{multiviewmoe}, or joint architectures over 2D, 3D and sequence
\citep{mumo}. Other designs couple the views during pretraining. DVMP \citep{dvmp} pretrains a
SMILES Transformer and a graph neural network jointly with a cross-view consistency loss; its
recommended downstream model is the Transformer branch alone, and adding the graph branch at
prediction time improves results only slightly. MoleBLEND \citep{moleblend} blends atom-pair
relations from the 2D graph and the 3D conformer into the input of a single Transformer. When the
modalities shape each other during training, a downstream gain mixes the information one view adds
to the other with a better representation learned because the other view was present. Neither paper
measures whether the learned representations carry complementary task information.

\paragraph{Our setting.}
We study the simplest member of this family: independently pretrained encoders, kept frozen and
combined by late fusion in a small head. Because no modality can reshape another, any benefit of
fusion must come from information the representations already carry. The line graph has also been used to give bonds first-class status
in contrastive pretraining \citep{lemon}, and graph autoencoders have been combined with other
modalities under other tokenisations \citep{turbogae}; rather than compare these designs, we ask
what such graph encoders add once a pretrained chemical language model is present. Work on
missing modalities \citep{ibmresilient} asks how a model behaves when a modality is absent at test
time; we ask whether the modality carried task information that the others lacked.

\paragraph{Multimodal versus unimodal models outside chemistry.}
Multimodal learning spans many fusion strategies \citep{baltrusaitis2019survey}, yet multimodal models
often fail to beat their best unimodal counterpart. In video classification,
jointly trained late-fusion networks over audio, RGB frames and optical flow are often worse than
the best unimodal network, which \citet{wang2020multimodal} attribute to overfitting and to
modalities that overfit and generalise at different rates. \citet{huang2022competition} prove that
under joint training the modalities compete, so that some encoders never learn their modality's
features, and \citet{du2023unimodal} show that jointly trained late-fusion models under-learn each
modality's own features. These explanations concern joint end-to-end optimisation. Our encoders
are trained separately and frozen, which rules these effects out by construction, so a failure of
fusion in our setting points to the information the representations carry. \citet{du2023unimodal} also note that
the benefit of joint training depends on whether some features can be obtained only from the
combination of modalities, which is the role synergy plays in our analysis.

\paragraph{Instruments.}
In Section~\ref{sec:mech2} we decompose label information into redundancy, uniqueness and synergy
\citep{pidwb}, estimated as \emph{usable information} \citep{vinfo} and cross-checked under the BROJA
definition \citep{broja}. Cross-modal attention has been studied as a fusion primitive outside chemistry
\citep{attnbottleneck}; we ask whether the synergy it is designed to exploit is present in molecular
representations.

\section{The System Under Study}
\label{sec:system}

We study a deliberately simple architecture that fuses three views of a molecule: a \emph{node}
embedding from a graph autoencoder over the molecular graph, an \emph{edge} embedding from a second
autoencoder over its line graph, and an embedding from a pretrained chemical language model. We do
not propose this architecture as a new state of the art; we use it as a \emph{controlled testbed}.
Independent per-modality encoders with late fusion form a common recipe for multimodal
molecular models, which differ mainly in their encoders and in how elaborate the fusion head is.

\paragraph{Molecular and line graphs.}
In the molecular graph, atoms are nodes with 20-dimensional features (hybridisation, chirality,
atomic number, aromaticity, charge and similar), and bonds carry 19-dimensional features (type,
stereochemistry, conjugation, ring membership and similar). In the \emph{line graph}
\citep{chen2019lgnn}, every bond
becomes a node, and two bond-nodes are adjacent when they share an atom; one graph thus centres
atoms and the other bonds (full features in Appendix~\ref{app:arch}).

\paragraph{Graph autoencoders.}
Two graph autoencoders \citep{kipf2016vgae} with GCN layers \citep{kipf2017gcn} are trained independently and without labels, one on
molecular graphs and one on line graphs, to reconstruct their input node features under a
mean-squared error objective. Mean-pooling the encoder outputs gives one node embedding and one
edge embedding per molecule.

\paragraph{Graph encoder capacity.}
A null result for the graph modalities is informative only if the graph encoders have adequate
capacity, so we size them generously. With two layers, a central atom sees the whole molecule in
only $8\%$ of Tox21 graphs (mean radius $5.1$ bonds), and a small latent would be dwarfed by the
language model's 384 dimensions. We therefore use four dimension-expanding GCN layers
($20\!\to\!64\!\to\!128\!\to\!256\!\to\!512$) with an input skip and a mirrored decoder, which
raises whole-molecule coverage to $47\%$ (Appendix~\ref{app:arch}). This choice works against our
conclusion: the graph encoders are sized deliberately, while the language model is used off the
shelf.

\paragraph{Chemical language model.}
SMILES strings are encoded with ChemBERTa-77M-MTR \citep{chemberta}, a transformer pretrained
on 77M molecules with a multi-task regression objective. We take the 384-dimensional
\texttt{[CLS]} embedding and keep the model frozen. In the text we call this modality the language
model (LM); tables and figures label it BERT (B), next to node (N) and edge (E).

\paragraph{Fusion variants.}
Each modality passes through an affine-free LayerNorm \citep{ba2016layernorm}, and the fused
representation is read out by an MLP head ($[256,64]$, dropout $0.2$; \citealt{srivastava2014dropout}). We evaluate seven variants: the single modalities N, E and
B; the graph pair N+E; the full concatenation N+E+B; N+E+B with \emph{modality dropout} \citep{neverova2016moddrop}, which
zeroes each modality with probability $0.25$ during training while keeping at least one; and N+E+B
with \emph{cross-modal attention}, in which each modality becomes a 512-dimensional token and one
four-head attention block \citep{vaswani2017attention} lets the three tokens attend to one another before mean-pooling.

\begin{table}[t]\centering\footnotesize
\caption{Attention is best on \textbf{0/8} classification datasets, and most within-row gaps are inside seed noise (paired tests in Figure~\ref{fig:teaser}). ROC-AUC, mean$\pm$std over 20 seeds, each with its own scaffold split; B: ChemBERTa-77M-MTR \citep{chemberta}; dataset sources in Table~\ref{tab:setup}; bold marks the nominal best per row. $^{\dagger}$BBBP is above commonly quoted values because of our internal split (Section~\ref{sec:setup}).}\label{tab:clf}
\setlength{\tabcolsep}{3pt}
\begin{tabular}{lccccccc}\toprule
Dataset & Node (N) & Edge (E) & BERT (B) & N\! + \!E & N\! + \!E\! + \!B & \shortstack{N\! + \!E\! + \!B\\(mod.\ dropout)} & \shortstack{N\! + \!E\! + \!B\\(attention)}\\\midrule
BACE & 0.7871{\scriptsize$\pm$0.039} & 0.6267{\scriptsize$\pm$0.076} & 0.8369{\scriptsize$\pm$0.019} & 0.7697{\scriptsize$\pm$0.049} & 0.8385{\scriptsize$\pm$0.020} & \textbf{0.8438{\scriptsize$\pm$0.020}} & 0.8133{\scriptsize$\pm$0.027}\\
BBBP$^{\dagger}$ & 0.8719{\scriptsize$\pm$0.027} & 0.7827{\scriptsize$\pm$0.034} & 0.8886{\scriptsize$\pm$0.021} & 0.8664{\scriptsize$\pm$0.020} & 0.8982{\scriptsize$\pm$0.019} & \textbf{0.9015{\scriptsize$\pm$0.024}} & 0.8677{\scriptsize$\pm$0.026}\\
ClinTox & \textbf{0.8148{\scriptsize$\pm$0.063}} & 0.5016{\scriptsize$\pm$0.069} & 0.7176{\scriptsize$\pm$0.107} & 0.7457{\scriptsize$\pm$0.079} & 0.7364{\scriptsize$\pm$0.086} & 0.7476{\scriptsize$\pm$0.091} & 0.6900{\scriptsize$\pm$0.096}\\
HIV & 0.7267{\scriptsize$\pm$0.023} & 0.6270{\scriptsize$\pm$0.037} & \textbf{0.7595{\scriptsize$\pm$0.023}} & 0.7131{\scriptsize$\pm$0.017} & 0.7443{\scriptsize$\pm$0.023} & 0.7532{\scriptsize$\pm$0.025} & 0.7518{\scriptsize$\pm$0.022}\\
MUV & 0.7015{\scriptsize$\pm$0.038} & 0.6913{\scriptsize$\pm$0.031} & 0.7497{\scriptsize$\pm$0.032} & 0.7061{\scriptsize$\pm$0.035} & \textbf{0.7654{\scriptsize$\pm$0.023}} & 0.7254{\scriptsize$\pm$0.035} & 0.7221{\scriptsize$\pm$0.059}\\
SIDER & 0.5946{\scriptsize$\pm$0.028} & 0.5602{\scriptsize$\pm$0.028} & 0.5885{\scriptsize$\pm$0.027} & 0.5971{\scriptsize$\pm$0.027} & \textbf{0.5985{\scriptsize$\pm$0.028}} & 0.5922{\scriptsize$\pm$0.031} & 0.5769{\scriptsize$\pm$0.025}\\
Tox21 & 0.7249{\scriptsize$\pm$0.011} & 0.6687{\scriptsize$\pm$0.016} & 0.7521{\scriptsize$\pm$0.011} & 0.7246{\scriptsize$\pm$0.010} & 0.7675{\scriptsize$\pm$0.011} & \textbf{0.7801{\scriptsize$\pm$0.012}} & 0.7463{\scriptsize$\pm$0.013}\\
ToxCast & 0.6508{\scriptsize$\pm$0.012} & 0.5782{\scriptsize$\pm$0.015} & \textbf{0.6936{\scriptsize$\pm$0.013}} & 0.6502{\scriptsize$\pm$0.009} & 0.6886{\scriptsize$\pm$0.014} & 0.6933{\scriptsize$\pm$0.009} & 0.6496{\scriptsize$\pm$0.011}\\
\midrule
Average & 0.7340 & 0.6296 & 0.7483 & 0.7216 & \textbf{0.7547} & 0.7546 & 0.7272\\
\bottomrule\end{tabular}\end{table}

\section{Experimental Setup}
\label{sec:setup}

We evaluate on all eleven MoleculeNet benchmarks \citep{wu2018moleculenet}. Eight are
classification tasks scored by ROC-AUC: BACE \citep{subramanian2016bace}, BBBP
\citep{martins2012bbbp}, ClinTox \citep{gayvert2016clintox}, HIV, MUV \citep{rohrer2009muv},
SIDER \citep{kuhn2016sider}, Tox21 \citep{huang2016tox21} and ToxCast \citep{richard2016toxcast}.
Three are regression tasks scored by RMSE: ESOL \citep{delaney2004esol}, FreeSolv
\citep{mobley2014freesolv} and Lipophilicity.

\paragraph{Splits.}
Every dataset is partitioned $80/10/10$ into training, validation and test sets by a
\emph{randomised scaffold split}: molecules are grouped by Bemis--Murcko scaffold
\citep{bemismurcko}, and whole scaffold groups are assigned to the three sets at random rather than
ordered by size. No scaffold appears in more than one set, so every test molecule has a scaffold
unseen in training. The autoencoders are trained without labels on the pooled training molecules; no test molecule
is seen during pretraining. Fusion heads are trained on the training set and model-selected on the validation set.

\paragraph{Main ablation: twenty seeds, twenty splits.}
The main ablation (Section~\ref{sec:fusion}) uses \textbf{20 seeds}. Each seed draws its own
randomised scaffold split, retrains both graph autoencoders from scratch and trains every fusion
variant, so the 20 runs are evaluated on 20 different scaffold-disjoint test sets, and the spread
across seeds includes split variation. Within a seed all variants share the same split, so we
compare two variants with a paired Wilcoxon signed-rank test \citep{wilcoxon1945} over the 20 seeds,
Holm-corrected \citep{holm1979} across datasets ($p_{\text{Holm}}$).

\paragraph{Auxiliary studies: the frozen-feature protocol.}
The remaining studies (probing, information estimates, representational analyses, attention
baselines, fingerprint replacement, 3D geometry and the prediction study) hold one split fixed: the
split of one of the 20 seeds. The encoders are pretrained once on it, and only the seed of the
trained head or estimator varies (counts are given with each study). We call this the
\emph{frozen-feature protocol}; its absolute values are comparable with one another but not with
the main ablation.

Because our splits are generated internally, absolute scores are not comparable with published
leaderboards (our BBBP scores, for instance, are well above commonly quoted values); every claim
compares variants trained and evaluated under the same protocol.

\begin{table}[t]\centering\footnotesize
\caption{The full concatenation is best on ESOL and FreeSolv, the language model alone on Lipophilicity, and attention on none. RMSE (lower is better), mean over the same 20 seeds and splits as Table~\ref{tab:clf}; dataset sources in Table~\ref{tab:setup}; best per row in bold.}\label{tab:reg}
\setlength{\tabcolsep}{4pt}
\begin{tabular}{lccccccc}\toprule
Dataset & Node (N) & Edge (E) & BERT (B) & N\! + \!E & N\! + \!E\! + \!B & \shortstack{N\! + \!E\! + \!B\\(mod.\ dropout)} & \shortstack{N\! + \!E\! + \!B\\(attention)}\\\midrule
ESOL & 1.0860 & 2.0867 & 0.8528 & 1.1558 & \textbf{0.8149} & 0.8459 & 0.8975\\
FreeSolv & 3.4727 & 5.1529 & 2.3878 & 3.7298 & \textbf{2.2855} & 2.5036 & 2.6864\\
Lipophilicity & 1.0550 & 1.1239 & \textbf{0.7414} & 1.0714 & 0.7684 & 0.7585 & 0.8230\\
\bottomrule\end{tabular}\end{table}

\section{Does Fusion Help?}
\label{sec:fusion}

We test two claims separately: that adding graph modalities to the language model improves
prediction, and that a fusion mechanism modelling interactions between modalities improves it
further. Table~\ref{tab:clf} reports classification and Table~\ref{tab:reg} regression.

\paragraph{Adding the graph modalities does not help consistently.}
Averaged over the eight classification benchmarks, the full concatenation beats the language model
by only $+0.006$ ROC-AUC, despite two additional encoders and 1024 extra input dimensions. A
graph-containing variant is nominally best on eight of eleven datasets, but by margins of a few
thousandths; with seven variants, six of which contain a graph modality, one of them is likely to
come first. The paired tests settle it: fusion \textbf{significantly helps on three} datasets
(Tox21, BBBP, ESOL), \textbf{significantly hurts on three} (ToxCast, HIV, Lipophilicity), and has
\textbf{no significant effect on five} (Figure~\ref{fig:teaser}; Appendix~\ref{app:sig}).

\paragraph{Cross-modal attention never wins.}
Cross-modal attention trails plain concatenation by $0.027$ ROC-AUC averaged over the classification
benchmarks, and is \textbf{the
best variant on none of the eleven datasets}. Concatenation is significantly better on \textbf{nine
of eleven}, and attention is significantly better on \textbf{none}; only on HIV is attention's mean
higher ($0.7518$ against $0.7443$, $p=0.20$).

The variant that wins most often is \emph{modality dropout}: it is best on three of the eight
classification datasets and significantly better than plain concatenation on Tox21 ($p<0.001$).
This is what redundancy predicts. Modality dropout adds no information and models no interaction;
it regularises the head by randomly \emph{removing} modalities during training, which can help only
when the removed modalities are largely redundant.

\paragraph{The graph modalities are also redundant with each other.}
The edge encoder alone reaches only $0.6296$ ROC-AUC, and adding it to the node encoder lowers the
score from $0.7340$ to $0.7216$. The line graph is included on the premise that bond-centric
structure complements atom-centric structure; here it does not. The rest of the paper explains
these results through the information the representations carry.

\section{Mechanism I: What the Encoders Represent}
\label{sec:mech1}

\begin{figure}[t]
\centering\includegraphics[width=0.72\linewidth]{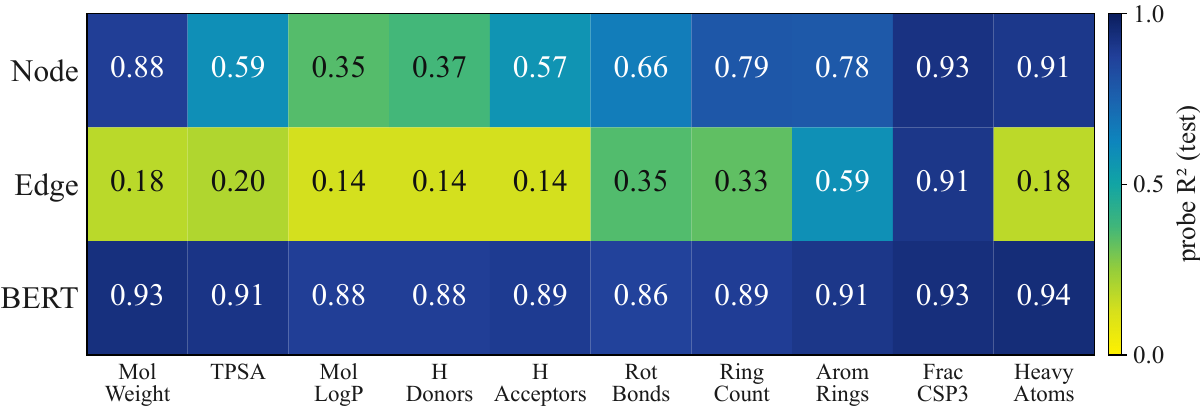}
\caption{The language model (BERT) decodes every property at least as well as either graph
encoder, narrowly so on FracCSP3. Held-out linear-probe $R^2$ per modality and RDKit descriptor \citep{rdkit},
mean over the 11 datasets.}
\label{fig:probe}
\end{figure}

We first ask what the graph encoders represent that the language model does not. We take ten
standard RDKit descriptors \citep{rdkit}, spanning size (molecular weight, heavy-atom count), topology (ring
count, aromatic rings, rotatable bonds, fraction of sp$^3$ carbons) and pharmacophoric character
(logP, \citealt{wildman1999logp}; topological polar surface area, \citealt{ertl2000tpsa}; hydrogen-bond
donors and acceptors). We fit a \emph{linear} probe \citep{alain2017probes} for every descriptor on
every frozen embedding and report its held-out coefficient of determination $R^2$
(Figure~\ref{fig:probe}). A linear probe succeeds only when a property is linearly encoded, so
it measures the representation rather than the probe.

\paragraph{The language model recovers every property.}
Its held-out $R^2$ ranges from $0.86$ to $0.94$ across all ten descriptors, including ring and
aromatic-ring counts, which one might expect to require an explicit graph.

\paragraph{The graph encoders learn real chemistry, but less of it.}
The node encoder recovers the fraction of sp$^3$ carbons ($R^2=0.93$), heavy-atom count ($0.91$)
and molecular weight ($0.88$), as one expects of a message-passing encoder \citep{gilmer2017mpnn}, but not properties that
topology alone does not determine: logP ($0.35$), hydrogen-bond donors ($0.37$) and polar surface
area ($0.59$). The edge encoder is weaker still. On all ten descriptors the better of the two graph
encoders falls below the language model: by $0.54$ for logP and $0.51$ for hydrogen-bond donors, and
by $0.10$ and $0.13$ even for ring and aromatic-ring counts (Appendix~\ref{app:probe}). On these
descriptors the graph representations are \emph{subsumed} by the language model, consistent with
the small fusion gains of Section~\ref{sec:fusion}.

The descriptors are a proxy: a graph encoder might carry task-relevant information that no
descriptor names. The next section therefore measures the information about the labels themselves.

\section{Mechanism II: The Information Carries Little Synergy}
\label{sec:mech2}

Probing shows which concepts a modality encodes. Whether a fusion mechanism can help depends instead
on how the information \emph{about the labels} is shared between modalities. We treat
the language model ($\rva$) and the concatenated graph encoders ($\rvb$) as two sources predicting a
target $\ry$. Partial information decomposition (PID; \citealt{pidwb}) splits the information the pair carries about
$\ry$ into four non-negative terms,
\begin{equation}
I(\rva,\rvb;\ry) \;=\; R + U_{\rva} + U_{\rvb} + S,
\label{eq:pid}
\end{equation}
where $R$ is \emph{redundant} (available from either source alone), $U_{\rva}$ and $U_{\rvb}$ are
\emph{unique} (available from one source only), and $S$ is \emph{synergistic} (available only from
the two together).

\paragraph{Estimators.}
Estimating these terms from 384- and 1024-dimensional embeddings with a few hundred to a few
thousand labelled molecules requires estimators that can see nonlinear structure, and we validate
each against planted ground truth. Our primary estimator is \emph{usable information}
\citep{vinfo}, the information about $\ry$ that a model class $\gV$ can extract from a source
$\rvx$. With $H_{\gV}(\ry\mid\rvx)$ the held-out loss of the predictor in $\gV$ trained on $\rvx$
(cross-entropy for classification, Gaussian negative log-likelihood for regression) and
$H_{\gV}(\ry)$ that of the training prior,
\begin{equation}
I_{\gV}(\rvx\to\ry)\;=\;H_{\gV}(\ry)-H_{\gV}(\ry\mid\rvx),
\qquad
I_{\gV}(\rvb\to\ry\mid\rva)\;=\;H_{\gV}(\ry\mid\rva)-H_{\gV}(\ry\mid\rva,\rvb),
\label{eq:vinfo}
\end{equation}
where the conditional form follows \citet{condprobe}: both predictors take the input
$[\rva;\rvb]$, with $\rvb$ zeroed in the first. We take $\gV$ to be the fusion head's own MLP,
average over five training seeds, and report 95\% bootstrap intervals \citep{efron1979} over test
molecules (Appendix~\ref{app:vinfo}). Quantities are in nats. Because the estimates are held out, they can be
negative: an input that carries nothing usable only adds variance. Below, $I(\cdot)$ denotes these
estimates.

Usable information is not itself a decomposition, but it bounds synergy under any decomposition
whose redundancy is at most either source's information, $R\le\min\{I(\rva;\ry),I(\rvb;\ry)\}$, as
holds for BROJA and minimum mutual information. Substituting into \eqref{eq:pid},
\begin{equation}
S \;=\; I(\rva,\rvb;\ry)-I(\rva;\ry)-I(\rvb;\ry)+R
\;\le\; I(\rva,\rvb;\ry)-\max\{I(\rva;\ry),I(\rvb;\ry)\}\;=:\;S_{\max}.
\label{eq:smax}
\end{equation}
To estimate the terms individually we use a second definition, BROJA \citep{broja}, with the two
estimators of \citet{pidliang}: \emph{Batch}, a neural estimator on the raw embeddings, and
\emph{CVX}, an exact convex program on a clustered representation, each corrected with a
label-permutation null (Appendix~\ref{app:broja}). The closed-form linear-Gaussian decomposition of
\citet{barrettpid} serves as a linear reference (Appendix~\ref{app:pid}).

\paragraph{Positive control.}
A small synergy estimate is meaningful only if the estimator could have returned a large one. We
therefore plant labels with a known decomposition on the real Tox21 embeddings
(Table~\ref{tab:posctrl}). For a pure XOR label carrying $0.357$ nats of synergy, the
linear-Gaussian estimator reports exactly zero, since an XOR of two thresholds is invisible to a
linear readout. The nonlinear estimators recover most of it: $0.289$ nats for the usable-information
ceiling, $0.314$ for BROJA Batch and $0.221$ for CVX, with the same picture at BACE training-set
size (Appendix~\ref{app:posctrl}). Where no synergy is planted, every estimate lies within $0.05$
nats of zero.

\begin{table}[t]\centering\small
\caption{Nonlinear estimators recover planted synergy; the linear-Gaussian estimator \citep{barrettpid} does not.
Estimated synergy (nats) for labels planted on the real Tox21 embeddings ($\rva$ = LM, $\rvb$ = graph
encoders; a random, not scaffold, $6239/782/783$ split, Appendix~\ref{app:posctrl}). With $a$ and $b$ the first principal component of each source, thresholded at its
median, the label is $a$ (unique), $a$ with $\rvb$ replaced by a random linear map of
$\rva$ (redundant), $a\oplus b$ (synergy) or $a\wedge b$ (AND); 10\% label noise except for AND.
\emph{Exact}: the decomposition of the realised discrete signals on the test sample.
Usable-information columns \citep{vinfo} report the synergy ceiling $S_{\max}$; BROJA columns use the Batch and CVX estimators of \citet{pidliang}, and CVX is null-corrected.}\label{tab:posctrl}
\setlength{\tabcolsep}{4pt}
\begin{tabular}{lcccccc}\toprule
 & & \multicolumn{1}{c}{Linear-} & \multicolumn{2}{c}{Usable information} & \multicolumn{2}{c}{BROJA}\\
\cmidrule(lr){4-5}\cmidrule(lr){6-7}
Planted structure & Exact & Gaussian & linear & MLP & Batch & CVX\\\midrule
Unique to $\rva$ & 0.001 & 0.000 & $-$0.013 & 0.013 & 0.030 & 0.004\\
Redundant & 0.000 & 0.002 & $-$0.001 & $-$0.008 & $-$0.038 & 0.017\\
Synergy (XOR) & \textbf{0.357} & \textbf{0.000} & \textbf{$-$0.011} & \textbf{0.289} & \textbf{0.314} & \textbf{0.221}\\
AND (redundancy + synergy) & 0.336 & 0.193 & 0.264 & 0.330 & 0.297 & 0.211\\
\bottomrule\end{tabular}\end{table}

\paragraph{The value of a modality.}
By the chain rule, the information a second modality adds to a model that already has the first is
\begin{equation}
I(\rvb;\ry \mid \rva) \;=\; I(\rva,\rvb;\ry) - I(\rva;\ry) \;=\; U_{\rvb} + S ,
\label{eq:value}
\end{equation}
its unique information plus its synergy; redundancy, however large, contributes nothing. Both terms
are non-negative, so the quantity vanishes only when the modality carries neither task information
the model lacks \emph{nor} an interaction with what it already has. Its left-hand side is the
conditional estimate of \eqref{eq:vinfo}, so it can be measured without fixing how a particular
decomposition splits $U_{\rvb}$ and $S$.

\paragraph{Why this quantity matters.}
Zero conditional mutual information \emph{is} conditional independence:
\begin{equation}
\begin{aligned}
I(\rvb;\ry\mid\rva)=0
&\;\Longleftrightarrow\; \rvb \perp \ry \mid \rva\\
&\;\Longrightarrow\; p(\ry\mid\rva,\rvb)=p(\ry\mid\rva).
\end{aligned}
\label{eq:indep}
\end{equation}
The Bayes-optimal predictor from $(\rva,\rvb)$ is then \emph{identical} to that from $\rva$ alone,
under any loss, so no fusion architecture (attention, gating or expert routing) can recover what is
not conditionally there. Whether a better fusion head could help can therefore be assessed by
measuring \eqref{eq:value} rather than by trying more heads. \Eqref{eq:indep} concerns Shannon
information, whereas usable information is relative to a model class; our claim is the operational
one, that a fusion head from the same class cannot exploit information the class cannot use.
Section~\ref{sec:predict} tests the criterion against an attention head, which belongs to a
different class.

\begin{figure}[t]\centering
\includegraphics[width=0.92\linewidth]{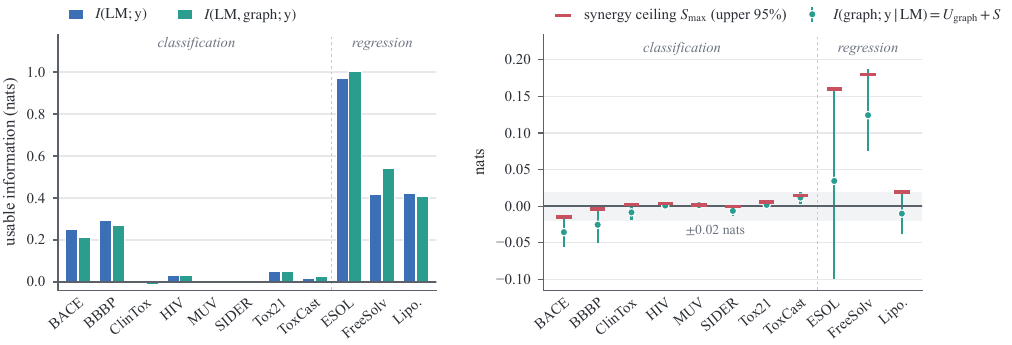}
\caption{The graph encoders add almost no usable information to the language model. Usable
information \citep{vinfo} in nats (MLP model class; 95\% bootstrap intervals over test molecules; LM $=\rva$,
graph $=\rvb$). \textbf{Left:} $I(\text{LM};\ry)$ and $I(\text{LM},\text{graph};\ry)$. \textbf{Right:} what the
graph adds,
$I(\text{graph};\ry\mid\text{LM})=U_{\text{graph}}+S$, and the upper end of the 95\% interval of the
synergy ceiling $S_{\max}$ (equation~\ref{eq:smax}). Shaded band: $\pm0.02$ nats. Full numbers in
Table~\ref{tab:vinfo}.}
\label{fig:vinfo}
\end{figure}

\begin{figure}[t]\centering
\begin{minipage}[b]{0.49\linewidth}\centering\includegraphics[width=\linewidth]{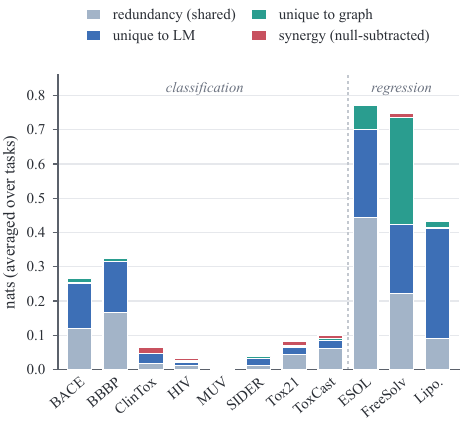}\end{minipage}\hfill
\begin{minipage}[b]{0.49\linewidth}\centering\includegraphics[width=\linewidth]{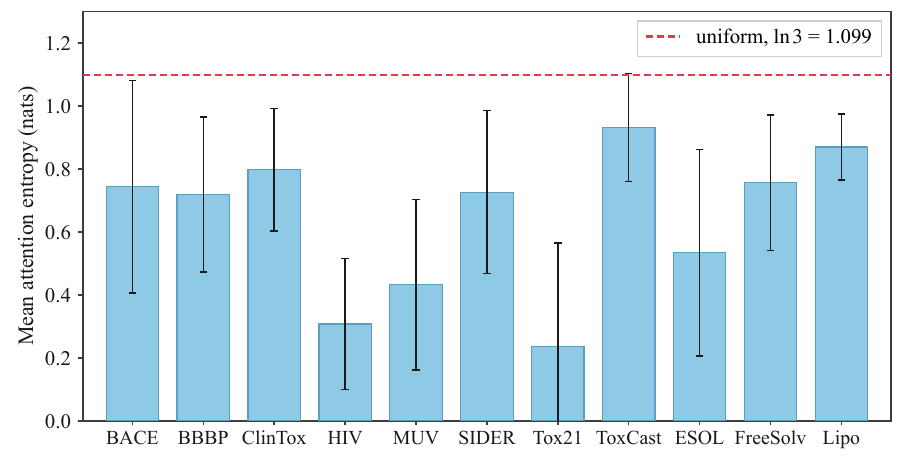}\end{minipage}\\
\begin{minipage}[t]{0.49\linewidth}
\caption{Synergy is at most $0.017$ nats on every dataset. BROJA decomposition \citep{broja} with the Batch
estimator of \citet{pidliang}, mean of 3 seeds, in nats averaged over tasks: redundancy, information unique to the language model,
information unique to the graph encoders, and synergy minus a label-permutation null. Full numbers,
with the CVX estimator, in Table~\ref{tab:broja}.}
\label{fig:broja}
\end{minipage}\hfill
\begin{minipage}[t]{0.49\linewidth}
\caption{Attention is selective rather than collapsed to averaging. Mean entropy $H$ of the
cross-modal attention weights per dataset (dashed line: uniform attention, $\ln 3$).}
\label{fig:entropy}
\end{minipage}
\end{figure}

\paragraph{Synergy is small, and the estimators agree.}
Under usable information, the upper end of the 95\% interval for the synergy ceiling
(equation~\ref{eq:smax}) is at most $0.02$ nats on nine of the eleven benchmarks
(Figure~\ref{fig:vinfo}). The exceptions are the two smallest regression sets, ESOL ($0.16$; 113
test molecules) and FreeSolv ($0.18$; 65), whose intervals are wide. BROJA agrees: Batch puts
null-corrected synergy at no more than $0.017$ nats on every dataset (Figure~\ref{fig:broja}), and
the coarser CVX estimator at no more than $0.085$ (Table~\ref{tab:broja}). The Batch and
usable-information values are an order of magnitude below the planted synergy the same estimators
recover.

Correspondingly, both sources together carry almost exactly what the language model carries
alone, $I(\rva,\rvb;\ry)\approx I(\rva;\ry)$ (Table~\ref{tab:vinfo}). What the graph adds,
$I(\rvb;\ry\mid\rva)$, is significantly positive on only three datasets: tiny on MUV ($0.001$ nats)
and ToxCast ($0.012$), and substantial only on FreeSolv ($0.124$, 95\% interval $[0.076,0.187]$).
On BACE and BBBP it is significantly \emph{negative}. BROJA identifies the FreeSolv information as
\emph{unique} to the graph ($U_{\rvb}=0.311$ nats, synergy $0.012$), not synergistic. FreeSolv is
thus the one benchmark on which the criterion says the graph should help a model that already has
the language model, and it does: RMSE falls from $2.298$ to $1.988$ under the frozen-feature
protocol (Table~\ref{tab:3d}), and from $2.388$ to $2.286$ over the 20 seeds, where the gain does not
reach significance ($p=0.12$).

\begin{table}[t]\centering\small
\caption{No attention variant beats concatenation, and parameter count does not explain the gap.
Fusion heads on N+E+B features under the frozen-feature protocol (3 seeds; parameters counted for
Tox21). Transformer: pre-LN layers \citep{vaswani2017attention,xiong2020preln}. Mean ROC-AUC: over the eight classification datasets. Rel.\ diff.: mean over all eleven
datasets of the change against the main-ablation concatenation head (ROC-AUC, or RMSE reduction, in \%; positive
is better). Better: datasets on which the head beats concatenation. Sig.: datasets with a
significant gain/loss (paired $t$-test over seeds, $p<0.05$). $p$: Wilcoxon signed-rank test \citep{wilcoxon1945} across
datasets. Head details in Appendix~\ref{app:attention}.}\label{tab:attention}
\setlength{\tabcolsep}{4pt}
\begin{tabular}{lcccccc}\toprule
Fusion head & Params & Mean ROC-AUC & Rel.\ diff.\ (\%) & Better & Sig.\ $+$/$-$ & $p$\\\midrule
Concatenation (main-ablation head) & 0.38M & 0.7502 & -- & -- & -- & --\\
Concatenation, parameter-matched & 3.24M & 0.7484 & $-$0.2 & 5/11 & 1/0 & 1.000\\
Attention, 1 block (main-ablation head) & 1.92M & 0.7187 & $-$8.1 & 0/11 & 0/5 & $<$.001\\
Attention, 2 blocks & 2.98M & 0.6198 & $-$35.4 & 0/11 & 0/1 & $<$.001\\
Attention, 3 blocks & 4.03M & 0.5105 & $-$53.7 & 0/11 & 0/9 & $<$.001\\
Transformer, 1 layer & 3.24M & 0.7201 & $-$8.4 & 0/11 & 0/3 & $<$.001\\
Transformer, 2 layers & 5.34M & 0.7101 & $-$13.0 & 0/11 & 0/3 & $<$.001\\
\bottomrule\end{tabular}\end{table}

\paragraph{Why this explains the attention result.}
Redundant and unique information can be read from the modalities \emph{separately}, so a
concatenation head exploits it directly. Synergy is the one term that exists only in the interaction
between the sources. An MLP over a concatenation can represent such interactions, so the difference
is not one of capacity but of inductive bias: cross-modal attention makes pairwise interaction
between modality tokens its computation, a bias towards recovering $S$. Here $S$ is at most $0.02$
nats on nine of eleven datasets under usable information and on all eleven under BROJA Batch, so
attention adds parameters, and the variance that comes with them, to target a quantity that is
nearly absent. The ablation and the decomposition are independent measurements, and they agree.

\section{Further Evidence}
\label{sec:support}

\paragraph{Stronger attention heads and a parameter-matched baseline.}
The attention head of the main ablation is a single attention block with more parameters than the
concatenation head (1.92M against 0.38M on Tox21), so it might lose because it is too weak or
because its extra parameters overfit. We test both under the frozen-feature protocol with three
seeds (Table~\ref{tab:attention}; Appendix~\ref{app:attention}). A concatenation head widened to
3.24M parameters matches the standard one (mean relative difference $-0.2\%$, Wilcoxon $p=1.0$), so
parameter count does not explain the gap. A one-layer transformer fusion head \citep{vaswani2017attention}, with residual connections, a feed-forward block, modality
embeddings and a read-out that keeps the tokens separate, performs on par with the single attention
block ($-8.4\%$ against $-8.1\%$), and a second layer lowers accuracy further ($-13.0\%$). Stacking
the attention block without residual connections degrades accuracy sharply, and with three blocks
the head fails to train on five of the eight classification datasets (ROC-AUC $0.500$). No
attention variant beats concatenation on any dataset. The gap is larger under this protocol than in
the twenty-seed ablation, but the ordering is the same.

\paragraph{Attention is selective, and still loses.}
For each molecule $m$ in the test set $\sM$, the attention block produces a $3\times3$ matrix
of weights $\alpha^{(m)}_{qk}$ over the three modality tokens (query $q$, key $k$; averaged over
the four heads). We average the entropy of each query's distribution over the keys:
\begin{equation}
H \;=\; \frac{1}{3|\sM|}\sum_{m\in\sM}\;\sum_{q=1}^{3}\;
\Big(-\!\sum_{k=1}^{3}\alpha^{(m)}_{qk}\ln \alpha^{(m)}_{qk}\Big).
\label{eq:entropy}
\end{equation}
Uniform attention, equivalent to plain averaging, gives the maximum $H=\ln 3=1.10$ nats. The mean
is $0.64$, from sharply peaked on Tox21 ($0.24$) to nearly flat on ToxCast ($0.93$)
(Figure~\ref{fig:entropy}). Attention is therefore selective rather than collapsed to averaging,
and it still loses: selective weighting can discard signal that down-weighted modalities carry,
whereas concatenation keeps all of it.

\paragraph{Representational similarity.}
The graph and language embeddings are far from geometrically interchangeable: their linear centred
kernel alignment (CKA; \citealt{cka}) is only $0.31$--$0.55$ (Appendix~\ref{app:cka}), despite nearly
identical label information. The redundancy that governs fusion therefore concerns task-relevant
content, not embedding geometry. Accordingly,
inter-modal similarity does not predict fusion gain (Spearman $\rho=-0.50$, $p=0.21$), whereas the
conditional information of \eqref{eq:value} does (Section~\ref{sec:predict}).

\begin{table}[t]\centering\footnotesize
\caption{Both results reproduce with Morgan fingerprints (M; \citealt{morgan}) in place of the language model: the graph modalities add no significant gain, and attention is best on \textbf{0/8} datasets. ROC-AUC, mean$\pm$std over 5 seeds under the frozen-feature protocol; best per row in bold.}\label{tab:morgan}
\setlength{\tabcolsep}{3pt}\begin{tabular}{lccccccc}\toprule
Dataset & Node (N) & Edge (E) & Morgan (M) & N\! + \!E & N\! + \!E\! + \!M & \shortstack{N\! + \!E\! + \!M\\(mod.\ dropout)} & \shortstack{N\! + \!E\! + \!M\\(attention)}\\\midrule
BACE & 0.7162{\scriptsize$\pm$0.011} & 0.6061{\scriptsize$\pm$0.024} & 0.8677{\scriptsize$\pm$0.008} & 0.7455{\scriptsize$\pm$0.004} & 0.8725{\scriptsize$\pm$0.003} & \textbf{0.8808{\scriptsize$\pm$0.010}} & 0.8521{\scriptsize$\pm$0.011}\\
BBBP & 0.8801{\scriptsize$\pm$0.006} & 0.7588{\scriptsize$\pm$0.021} & 0.8763{\scriptsize$\pm$0.009} & 0.8802{\scriptsize$\pm$0.007} & \textbf{0.8940{\scriptsize$\pm$0.004}} & 0.8935{\scriptsize$\pm$0.004} & 0.8520{\scriptsize$\pm$0.014}\\
ClinTox & 0.7360{\scriptsize$\pm$0.011} & 0.3598{\scriptsize$\pm$0.021} & 0.8954{\scriptsize$\pm$0.021} & 0.6694{\scriptsize$\pm$0.009} & 0.8909{\scriptsize$\pm$0.008} & \textbf{0.9002{\scriptsize$\pm$0.010}} & 0.8626{\scriptsize$\pm$0.038}\\
HIV & \textbf{0.7411{\scriptsize$\pm$0.009}} & 0.6255{\scriptsize$\pm$0.005} & 0.7154{\scriptsize$\pm$0.018} & 0.7307{\scriptsize$\pm$0.008} & 0.7136{\scriptsize$\pm$0.009} & 0.7165{\scriptsize$\pm$0.013} & 0.6870{\scriptsize$\pm$0.012}\\
MUV & 0.6257{\scriptsize$\pm$0.013} & 0.6424{\scriptsize$\pm$0.019} & 0.6187{\scriptsize$\pm$0.015} & \textbf{0.6798{\scriptsize$\pm$0.011}} & 0.6008{\scriptsize$\pm$0.010} & 0.6492{\scriptsize$\pm$0.021} & 0.5249{\scriptsize$\pm$0.029}\\
SIDER & 0.6210{\scriptsize$\pm$0.013} & 0.5751{\scriptsize$\pm$0.010} & 0.6510{\scriptsize$\pm$0.009} & 0.6155{\scriptsize$\pm$0.011} & 0.6537{\scriptsize$\pm$0.007} & \textbf{0.6570{\scriptsize$\pm$0.012}} & 0.6364{\scriptsize$\pm$0.005}\\
Tox21 & 0.7022{\scriptsize$\pm$0.006} & 0.6417{\scriptsize$\pm$0.012} & 0.7440{\scriptsize$\pm$0.007} & 0.7080{\scriptsize$\pm$0.007} & 0.7532{\scriptsize$\pm$0.006} & \textbf{0.7617{\scriptsize$\pm$0.010}} & 0.6888{\scriptsize$\pm$0.006}\\
ToxCast & 0.6598{\scriptsize$\pm$0.007} & 0.5755{\scriptsize$\pm$0.006} & 0.6604{\scriptsize$\pm$0.003} & 0.6616{\scriptsize$\pm$0.005} & \textbf{0.6679{\scriptsize$\pm$0.007}} & 0.6668{\scriptsize$\pm$0.004} & 0.5968{\scriptsize$\pm$0.006}\\
\bottomrule\end{tabular}\end{table}

\begin{table}[t]\centering\small
\caption{Geometry \emph{helps} solvation (ESOL, FreeSolv), does not help lipophilicity, and \emph{hurts} binding (BACE). Frozen-feature protocol (one fixed split), 20 head seeds (Lipophilicity: 5, not tested). $^{\uparrow}$/$^{\downarrow}$: significant improvement / degradation (paired Wilcoxon test, \citealt{wilcoxon1945}; $p<0.05$).}\label{tab:3d}
\setlength{\tabcolsep}{5pt}
\begin{tabular}{lcccccc}\toprule
 & \multicolumn{3}{c}{added to the language model} & \multicolumn{3}{c}{added to the full model}\\
\cmidrule(lr){2-4}\cmidrule(lr){5-7}
Dataset & B & B+3D & $p$ & N+E+B & N+E+B+3D & $p$\\\midrule
\multicolumn{7}{l}{\emph{Regression (RMSE, lower is better)}}\\
ESOL & 0.894 & 0.837$^{\uparrow}$ & $<$.001 & 0.827 & 0.804$^{\uparrow}$ & .007\\
FreeSolv & 2.298 & 1.990$^{\uparrow}$ & $<$.001 & 1.988 & 1.964 & .216\\
Lipophilicity & 0.681 & 0.697 & -- & 0.727 & 0.740 & --\\
\midrule\multicolumn{7}{l}{\emph{Classification (ROC-AUC, higher is better)}}\\
BACE & 0.833 & 0.816$^{\downarrow}$ & $<$.001 & 0.833 & 0.835 & .571\\
\bottomrule\end{tabular}\end{table}

\section{Generalisation Beyond the Language Model}
\label{sec:generalise}

A natural objection is that the graph encoders contribute little because the language model,
pretrained on 77M molecules, is an unusually strong partner, which would make our finding specific
to ChemBERTa. We therefore replace the language model with Morgan fingerprints (radius 2, 2048 bits;
\citealt{morgan}), an untrained, deterministic hash of substructures that should leave the graph
encoders room to contribute.

Both results reproduce (Table~\ref{tab:morgan}; frozen-feature protocol, five seeds). As single
modalities, the fingerprint and the language model, re-run under the same protocol, are
statistically indistinguishable (mean ROC-AUC $0.7536$ against $0.7370$; paired Wilcoxon across the
eight datasets, $p=0.74$). Adding the graph encoders to the fingerprint adds nothing significant
($+0.0022$, $p=0.46$), and cross-modal attention is again the best variant on \textbf{none} of the
eight datasets, trailing concatenation by $0.043$ ($p=0.008$).

\section{When \emph{Does} Fusion Help?}

\Eqref{eq:value} also says when a modality should help: when $I(\rvb;\ry\mid\rva)>0$, that is,
when it carries information that is both \emph{absent} from the modalities present and
\emph{relevant} to the target. We test this with a fourth modality, three-dimensional (3D)
conformation, which the molecular graph does not determine and whose relevance depends on the
property. We generate one conformer per molecule with ETKDG \citep{riniker2015etkdg,wang2020etkdgv3} and
MMFF relaxation \citep{halgren1996mmff} in RDKit \citep{rdkit}, summarise it with 204 global-shape descriptors, and add this modality on the three regression
sets and on BACE, a binding task (Appendix~\ref{app:3d}).

\paragraph{Geometry helps where it is relevant and hurts where it is not.}
On the two solvation tasks geometry helps (Table~\ref{tab:3d}): on ESOL it improves the language
model ($p<0.001$) and, unlike the graph modalities, still helps on top of the full model
($p=0.007$); on FreeSolv the gain over the language model is larger still ($p<0.001$). The criterion
agrees in sign, $I(\text{3D};\ry\mid\text{LM})=0.062$ nats on ESOL and $0.020$ on FreeSolv, with
wide intervals at 113 and 65 test molecules (Table~\ref{tab:3d_info}).

Geometry gives no benefit on Lipophilicity, and on BACE it \emph{significantly degrades} the
language model ($0.833\!\to\!0.816$, $p<0.001$). Here both terms of \eqref{eq:value} vanish:
$I(\text{3D};\ry\mid\text{LM})=-0.031$ $[-0.069,0.004]$ nats, so geometry carries no binding
information the language model lacks, and 204 extra descriptors only add variance. \emph{Global}
shape is close to a physical determinant of solvation, the surface a molecule presents to water,
but not of binding, which depends on the fit to a local pocket. Added to the full model, geometry
adds no measurable usable information on FreeSolv, Lipophilicity or BACE, matching the absence of a
significant gain there (Appendix~\ref{app:3d}).

\begin{table}[t]\centering\small
\caption{The criterion predicts fusion gains better than naive alternatives. Spearman correlation
\citep{spearman1904} across (dataset, addition) cells between a predictor estimated inside the training set and the gain
measured on the test set. $\Delta\rho$: criterion minus $I(\rvb;\ry)$, with paired-bootstrap \citep{efron1979} 95\%
interval. Within-dataset: mean per-dataset correlation (datasets with $\rho>0$). ROC-AUC: separation of
additions that significantly help ($p<0.05$ over seeds) from the rest. All cross-cell correlations of
the criterion have $p<10^{-6}$; within-dataset means have permutation $p\le2\times10^{-4}$.}\label{tab:predict}
\setlength{\tabcolsep}{4pt}
\begin{tabular}{lrccccccc}\toprule
 & & \multicolumn{3}{c}{Spearman $\rho$ with measured gain} & & & \\
\cmidrule(lr){3-5}
Fusion head & Cells & $I(\rvb;\ry\mid\rva)$ & $I(\rvb;\ry)$ & $I(\rva,\rvb;\ry)$ & $\Delta\rho$ vs.\ $I(\rvb;\ry)$ & Within-dataset & ROC-AUC\\\midrule
MLP (concatenation) & 170 & \textbf{0.51} & 0.34 & 0.26 & $+0.17$ [0.01, 0.35] & 0.54 (10/11) & 0.72\\
Linear & 170 & \textbf{0.44} & 0.27 & 0.26 & $+0.18$ [0.02, 0.34] & 0.56 (11/11) & 0.63\\
Cross-modal attention & 107 & \textbf{0.50} & 0.17 & $-$0.03 & $+0.32$ [0.13, 0.52] & 0.38 (9/11) & 0.83\\
\bottomrule\end{tabular}\end{table}

\section{Does the Criterion Predict?}
\label{sec:predict}

So far \eqref{eq:value} has explained results already in hand. We now test whether the criterion,
computed before any fusion head is trained, \emph{predicts} which additions help.

\paragraph{Protocol.}
We take seven inputs: the language model, Morgan fingerprints, the node encoder, the edge
encoder, both graph encoders, the full three-modality model, and 3D geometry. From them we form 18
additions of a modality $\rvb$ to inputs $\rva$, for example graph to language model, language model to
fingerprint, geometry to the full model (list in Appendix~\ref{app:predict}). Fourteen are
evaluated on all eleven benchmarks and the four involving geometry on the four 3D datasets, giving
170 (dataset, addition) cells. The \emph{prediction} is $I(\rvb;\ry\mid\rva)$ of \eqref{eq:vinfo},
estimated by five-fold cross-validation inside the training data; the test split is never used.
The \emph{measurement} is the seed-paired gain on the test split of three fusion heads trained on
$\rva$ and on $\rva$ plus $\rvb$: the MLP concatenation head (5 seeds), a linear head (5 seeds), and
cross-modal attention (3 seeds, 107 cells; its baseline on $\rva$ is the MLP head, because attention
over a single token is degenerate). The gain is the change in ROC-AUC, averaged over tasks, or the relative reduction in
RMSE.

\begin{figure}[t]\centering
\includegraphics[width=0.9\linewidth]{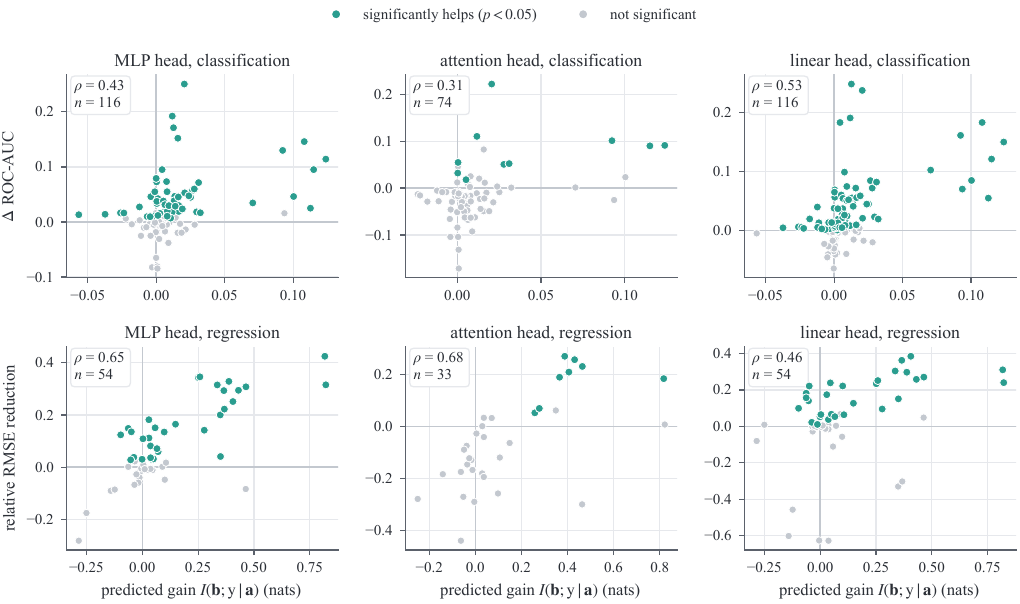}
\caption{The criterion predicts realised fusion gains. Each point is one (dataset, addition)
cell: $I(\rvb;\ry\mid\rva)$ estimated inside the training data (horizontal) against the gain on
the test split (vertical; top: change in ROC-AUC, bottom: relative RMSE reduction), for three
fusion heads. Teal marks additions that significantly help
(one-sided paired test over seeds, $p<0.05$); each panel gives the Spearman rank correlation
$\rho$ \citep{spearman1904} and the number of cells.}
\label{fig:predict}
\end{figure}

\paragraph{The criterion predicts gains.}
Across the 170 cells, the criterion ranks the realised gains of the MLP head with
Spearman $\rho=0.51$, of the linear head with $0.44$ and of the attention head with $0.50$
(Table~\ref{tab:predict}, Figure~\ref{fig:predict}). The ranking also holds within datasets, where
cells differ only in the modality added: the mean per-dataset correlation is $0.54$ for the MLP head
(positive on ten of eleven datasets) and $0.56$ for the linear head (positive on all eleven). The
criterion also outperforms the information $\rvb$ carries on its own,
$I(\rvb;\ry)$: for every head the difference in correlation is significant under a paired
bootstrap ($+0.17$, $+0.18$ and $+0.32$), and the criterion beats the joint information
$I(\rva,\rvb;\ry)$ by more. In other words, the gain is predicted by the information a modality
adds, not by the information it carries. Results by task type and
per task are in Table~\ref{tab:predict_full}.

\paragraph{Failure cases.}
The criterion fails in three places. On FreeSolv, with 574 training molecules, the MLP-class
estimate predicts no gain from the graph encoders ($-0.063$ nats) or from
geometry ($-0.049$), yet both help substantially (relative RMSE reductions of $14.8\%$ and $13.5\%$,
$p\le0.001$). The linear-class estimate predicts the graph gain correctly ($+0.096$) and performs about as well
overall;
at a few hundred molecules the simpler estimator is the safer one. On MUV, with about $0.001$ nats
per task, per-task estimates carry no predictive power ($\rho=0.02$). Finally, for the attention head \emph{within} datasets, $\rvb$'s own information predicts
slightly better than the criterion ($0.43$ against $0.38$).

\paragraph{Protocol dependence.}
Which datasets benefit depends on the protocol: adding the graph encoders to the language model helps significantly on ClinTox, MUV,
SIDER, ESOL and FreeSolv under the frozen-feature protocol, and on Tox21, BBBP and ESOL in the
twenty-seed ablation (Table~\ref{tab:wilcoxon}). The criterion therefore ranks additions within
a fixed pipeline, against gains measured under the protocol in which it is estimated.

\section{Discussion and Limitations}

Our study covers one widely used configuration, frozen per-modality encoders combined by late
fusion.

\paragraph{Joint training and learned geometry.}
Our encoders are frozen after label-free pretraining. Training them jointly could push them to
represent what the language model does not; our criterion predicts that this helps only to the
extent that joint training adds task information the language model lacks, which is a natural next
experiment. Our geometry consists of global-shape descriptors from a single conformer; a learned 3D
encoder \citep{unimol} or a conformer ensemble might capture the \emph{local} pocket geometry these
descriptors miss, which the criterion predicts could help on binding.

\paragraph{Information estimates.}
Our estimates measure what a stated model class can use, not Shannon information. They detect
planted synergy of a few tenths of a nat, but a richer class might extract interactions ours cannot.
On ESOL and FreeSolv (113 and 65 test molecules) the intervals are wide, and BROJA on regression
targets requires binning at quartiles.

\section{Conclusion}

For frozen encoders combined by late fusion, across eleven benchmarks and twenty seeds, adding
graph autoencoders to a pretrained chemical language model is as likely to reduce accuracy as to
improve it, and cross-modal attention is never the best way to combine them. The reason is
redundancy: the language model already recovers the chemistry the graph encoders represent, and
the modalities share their label information with little synergy.

The value of a modality is the information it adds to what the model already has,
$I(\rvb;\ry\mid\rva)=U_{\rvb}+S$. The graph modalities add almost none on most benchmarks, and global
geometry adds none on binding. Estimated before any fusion head is
trained, this criterion predicts which additions help, better than the information the added
modality carries on its own.

\bibliography{refs}
\bibliographystyle{tmlr}

\appendix
\section*{Appendix}

\noindent This appendix contains (i) full experimental and reproducibility details,
(ii) the complete result tables abridged in the paper, (iii) the full significance tests,
and (iv) the supporting analyses referenced but not shown in the main text.

\section{Datasets and Splits}
\label{app:data}
Table~\ref{tab:setup} lists the eleven MoleculeNet benchmarks \citep{wu2018moleculenet}.
Every dataset, classification and regression alike, is split by a randomised scaffold split into
$80/10/10$ train/validation/test sets. Molecules are grouped by Bemis--Murcko scaffold
\citep{bemismurcko}, and whole scaffold groups are assigned to the three sets at random. Molecules
that share a scaffold are therefore always kept in the same set, and every test molecule has a
scaffold unseen in training. Because the assignment is random rather than ordered by scaffold size,
large scaffolds are not systematically placed in training nor rare ones in test. For
multi-component SMILES the scaffold is computed on the largest fragment only, while the full SMILES
is kept for featurisation. In the main ablation each of the 20 seeds draws its own split, so the
20 runs use 20 different splits. The auxiliary studies instead use a single fixed split: the split of
one of these seeds, held fixed throughout. No predefined benchmark splits are used anywhere in this study.

Labels use a three-value encoding over molecule--task pairs: $-1$ denotes an inactive pair, $1$ an active
one, and $0$ an \emph{untested} pair. Untested entries are masked out of the loss; treating
them as negatives would corrupt training on the sparse assays (MUV, ToxCast).

We report ROC-AUC for classification and RMSE for regression, the metrics MoleculeNet
\citep{wu2018moleculenet} defines for these tasks. ROC-AUC is threshold-free and insensitive to
the heavy class imbalance of these assays; RMSE is the standard error measure for the continuous
physicochemical targets.

\begin{table}[htbp]\centering\small
\caption{Datasets (MoleculeNet). Randomised scaffold split ($80/10/10$; whole Bemis--Murcko scaffold groups assigned to the sets at random), drawn afresh for each of the 20 seeds in the main ablation; the auxiliary studies use the split of one of these seeds, held fixed. \#Mols is counted from our own split files and may differ by a few molecules from the canonical MoleculeNet totals. HIV and Lipophilicity are cited through MoleculeNet, which collected them from the DTP AIDS antiviral screen and a ChEMBL deposition.}\label{tab:setup}
\begin{tabular}{lccrll}\toprule
Dataset & Type & \#Tasks & \#Mols & Metric & Source\\\midrule
BACE & classification & 1 & 1513 & ROC-AUC & \citet{subramanian2016bace}\\
BBBP & classification & 1 & 1985 & ROC-AUC & \citet{martins2012bbbp}\\
ClinTox & classification & 2 & 1477 & ROC-AUC & \citet{gayvert2016clintox}\\
HIV & classification & 1 & 41120 & ROC-AUC & \citet{wu2018moleculenet}\\
MUV & classification & 17 & 93087 & ROC-AUC & \citet{rohrer2009muv}\\
SIDER & classification & 27 & 1427 & ROC-AUC & \citet{kuhn2016sider}\\
Tox21 & classification & 12 & 7823 & ROC-AUC & \citet{huang2016tox21}\\
ToxCast & classification & 617 & 8576 & ROC-AUC & \citet{richard2016toxcast}\\
ESOL & regression & 1 & 1126 & RMSE & \citet{delaney2004esol}\\
FreeSolv & regression & 1 & 642 & RMSE & \citet{mobley2014freesolv}\\
Lipophilicity & regression & 1 & 4200 & RMSE & \citet{wu2018moleculenet}\\
\bottomrule\end{tabular}\end{table}

\section{Architecture and Hyperparameters}
\label{app:arch}

\paragraph{Featurisation.}
Atoms carry a 20-dimensional vector: one-hot hybridisation (7) and chirality (4), plus atomic
number, aromaticity, hydrogen count, formal charge, ring membership, degree, implicit and
explicit valence, and atom index. Bonds carry 19 dimensions: one-hot bond type (4), stereo (8)
and direction (3), plus bond order, conjugation, ring membership and aromaticity. In the line
graph each bond becomes a node, two bond-nodes are adjacent when they share an atom, and bond
features are zero-padded to 20 dimensions so both graphs share an encoder input width.

\paragraph{Graph autoencoders.}
Encoder: four graph-convolutional layers $20\!\to\!64\!\to\!128\!\to\!256\!\to\!512$, ReLU,
dropout $0.2$, with a linear input skip ($20\!\to\!512$) added to the final layer. Decoder:
the mirror, $512\!\to\!256\!\to\!128\!\to\!64\!\to\!20$, with a skip ($512\!\to\!20$).
Trained to reconstruct input node features under mean-squared error (MSE), without labels, on the pooled set of
unique training molecules across all datasets; no test molecule is used. Adam \citep{kingma2015adam}, learning rate $0.01$, batch $512$, early stopping
on training loss with patience $20$; at most $201$ epochs (node and line graph).
Graph-level embeddings are mean-pooled encoder outputs.

\begin{figure}[t]\centering
\includegraphics[width=0.6\linewidth]{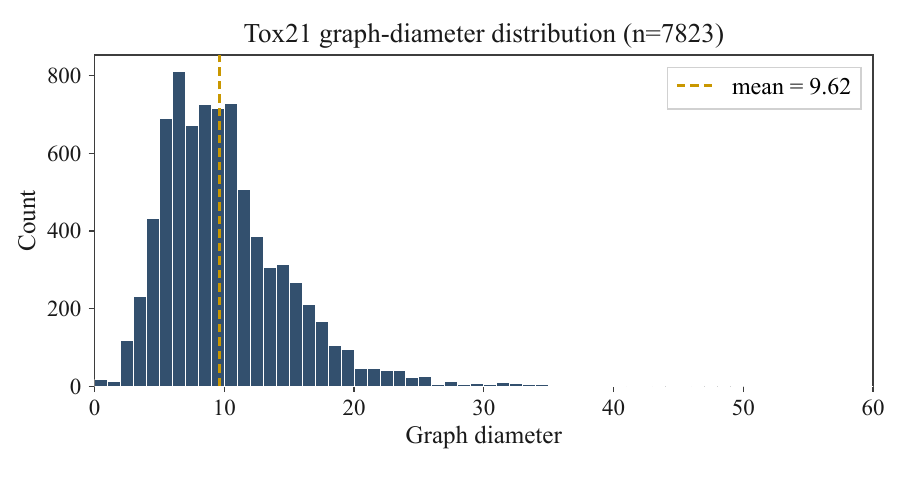}
\caption{Topological diameter of the Tox21 molecular graphs (mean $9.62$, $n=7823$). Depth was
chosen against the graph \emph{radius} (mean $5.12$): four layers approach that radius, leaving
the whole molecule visible to a central atom in $47\%$ of cases against $8\%$ for two layers.}
\label{fig:diam}
\end{figure}

The depth is set by the graph \emph{radius}, not the diameter. A $k$-layer message-passing encoder gives each atom a $k$-hop receptive field, so an atom $v$ sees
the \emph{entire} molecule $\gG$ exactly when its eccentricity
$\mathrm{ecc}(v)=\max_{u}d(v,u)$ (the largest shortest-path distance $d(v,u)$, in bonds, from $v$
to any other atom $u$) satisfies $\mathrm{ecc}(v)\le k$. Some atom therefore sees all
of $\gG$ if and only if
\begin{equation}
\mathrm{rad}(\gG)\;=\;\min_{v\in \gG}\mathrm{ecc}(v)\;\le\;k ,
\label{eq:radius}
\end{equation}
whereas the diameter $\max_v \mathrm{ecc}(v)$ is the requirement for \emph{every} atom to do so.
Over the $7823$ Tox21 graphs the mean radius is $5.12$ (median $5$), while the diameter (plotted
in Figure~\ref{fig:diam}) has mean $9.62$ (median $9$, min $0$, max $59$). Evaluating
\eqref{eq:radius}: a two-layer encoder satisfies it on only $8\%$ of the molecules, and four
layers on $47\%$. Four hops do not span every molecule ($4$ is short of $5.12$), but they
improve whole-molecule coverage six-fold over two layers.

\paragraph{Language model.}
ChemBERTa-77M-MTR \citep{chemberta}; the 384-dimensional \texttt{[CLS]} embedding is taken and
the model is frozen. As in the main text, figures and tables label this modality BERT (B) and the
node and edge encoders Node (N) and Edge (E).

\paragraph{Fusion head.}
Every modality passes through an affine-free LayerNorm. The head is an MLP $[256,64]$ with
ReLU and dropout $0.2$. Training: up to 200 epochs on the training set, keeping the epoch with
the best validation score; batch 64, Adam,
learning rate $10^{-3}$, weight decay $10^{-4}$; masked binary cross-entropy (classification)
or MSE on standardised targets (regression), with predictions inverse-transformed before RMSE
is computed. Modality dropout zeroes each modality independently with probability $0.25$ and
guarantees at least one survives. Cross-modal attention projects each modality to a
512-dimensional token and applies one multi-head attention block (4 heads, head dimension 128)
before mean-pooling.

\begin{table}[t]\centering\small
\caption{Paired Wilcoxon signed-rank tests \citep{wilcoxon1945} over the 20 seeds (paired by seed, so both variants share each seed's split), Holm-corrected \citep{holm1979} across datasets. $\Delta$ is (N+E+B $-$ comparator); for RMSE a negative $\Delta$ favours N+E+B. \checkmark\ marks significance at $\alpha=0.05$.}\label{tab:wilcoxon}
\begin{tabular}{llrrrc}\toprule
Dataset & Metric & $\Delta$ & $p$ & $p_{\text{Holm}}$ & sig.\\
\midrule\multicolumn{6}{l}{\emph{(a) N+E+B vs.\ cross-modal attention}}\\
Tox21 & ROC-AUC & +0.0212 & $<$.001 & $<$.001 & \checkmark\\
ToxCast & ROC-AUC & +0.0390 & $<$.001 & $<$.001 & \checkmark\\
MUV & ROC-AUC & +0.0433 & $<$.001 & $<$.001 & \checkmark\\
BBBP & ROC-AUC & +0.0305 & $<$.001 & $<$.001 & \checkmark\\
BACE & ROC-AUC & +0.0253 & $<$.001 & $<$.001 & \checkmark\\
SIDER & ROC-AUC & +0.0216 & .005 & .015 & \checkmark\\
ClinTox & ROC-AUC & +0.0463 & .053 & .106 & --\\
HIV & ROC-AUC & -0.0075 & .202 & .202 & --\\
ESOL & RMSE & -0.0826 & $<$.001 & $<$.001 & \checkmark\\
Lipophilicity & RMSE & -0.0546 & $<$.001 & $<$.001 & \checkmark\\
FreeSolv & RMSE & -0.4009 & $<$.001 & $<$.001 & \checkmark\\
\midrule\multicolumn{6}{l}{\emph{(b) N+E+B vs.\ language model alone}}\\
Tox21 & ROC-AUC & +0.0153 & $<$.001 & $<$.001 & \checkmark\\
ToxCast & ROC-AUC & -0.0051 & .002 & .012 & \checkmark\\
HIV & ROC-AUC & -0.0152 & .004 & .025 & \checkmark\\
BBBP & ROC-AUC & +0.0096 & .009 & .047 & \checkmark\\
SIDER & ROC-AUC & +0.0100 & .076 & .303 & --\\
ClinTox & ROC-AUC & +0.0187 & .105 & .316 & --\\
MUV & ROC-AUC & +0.0157 & .154 & .316 & --\\
BACE & ROC-AUC & +0.0017 & .546 & .546 & --\\
Lipophilicity & RMSE & +0.0270 & $<$.001 & $<$.001 & \checkmark\\
ESOL & RMSE & -0.0379 & .001 & .003 & \checkmark\\
FreeSolv & RMSE & -0.1024 & .123 & .123 & --\\
\bottomrule\end{tabular}\end{table}

\paragraph{Hyperparameter selection.}
The training hyperparameters are standard defaults, held fixed across all datasets and variants: learning rate $10^{-2}$ (autoencoders) and $10^{-3}$ (head), dropout $0.2$, and the
$[256,64]$ head. The one deliberately chosen hyperparameter is the graph-encoder depth and width:
we compared the two-layer default against the four-layer, dimension-expanding encoder and adopted
the latter on the receptive-field criterion of \eqref{eq:radius} (whole-molecule coverage
$8\%\!\to\!47\%$), not on validation performance. Model fitting uses early stopping on training
loss (autoencoders, patience $20$) and, for the head, the best validation epoch within a
$200$-epoch budget.

\paragraph{Seeds.}
The main ablation uses twenty seeds. Each seed draws its own randomised scaffold
split and retrains both graph autoencoders from scratch, so the seed governs the split,
autoencoder initialisation, head initialisation and batch order. The auxiliary studies use the
frozen-feature protocol (Section~\ref{sec:setup}): one pretraining run on the fixed split of
Appendix~\ref{app:data}, varying only the seed of the trained head or estimator. The probes and the
linear-Gaussian decomposition train no head and are deterministic given the frozen features.

\paragraph{Computing infrastructure.}
The twenty-seed ablation, the only part of the study requiring a GPU, was run on a single
NVIDIA Tesla T4 (16\,GB). All subsequent analyses (probing,
linear-Gaussian decomposition, CKA, attention entropy, fingerprint replacement, conformer generation and the 3D ablations) were run
on CPU. Software:
Ubuntu 22.04.5 LTS, Python 3.12.13, PyTorch 2.10.0 with CUDA 12.8 \citep{paszke2019pytorch}, PyTorch
Geometric 2.8.0 \citep{fey2019pyg}, transformers 5.0.0 \citep{wolf2020transformers}, scikit-learn
1.6.1 \citep{pedregosa2011sklearn}, SciPy 1.16.3 \citep{virtanen2020scipy}, RDKit 2026.03.4
\citep{rdkit}. The usable-information
and BROJA estimates, the positive control, the prediction study and the attention baselines were run on a laptop (Apple
M2, 8\,GB): on CPU, with the attention heads on the Metal backend, using PyTorch 2.10, PyTorch
Geometric 2.7, RDKit 2026.09.1 (Morgan fingerprints for the prediction study) and CVXPY 1.9.3 \citep{diamond2016cvxpy}
with the CLARABEL solver \citep{goulart2026clarabel} for BROJA CVX. No component of this study requires large-scale compute.

\section{Significance Tests}
\label{app:sig}
Table~\ref{tab:wilcoxon} reports the paired Wilcoxon signed-rank tests of the main ablation: (a) full concatenation against cross-modal attention, and (b) full
concatenation against the language model alone. Tests are paired by seed (all variants share each
seed's split) and Holm-corrected across datasets.

Concatenation is significantly better than attention on nine of eleven datasets and significantly
worse on none. The comparison against the language model alone shows no consistent effect: three
significant gains (Tox21, BBBP, ESOL), three significant losses (ToxCast, HIV, Lipophilicity), and
five ties.

\section{Probing: Full Numbers}
\label{app:probe}
Table~\ref{tab:probe} gives the values behind Figure~\ref{fig:probe}: held-out $R^2$ of a linear
probe, fit by ridge regression \citep{hoerl1970ridge} on frozen embeddings, for ten RDKit descriptors,
averaged over the eleven datasets. Probes are fit on the training set, with the ridge penalty
selected on the validation set, and evaluated on the test split.

For each descriptor $p$ we define the \emph{subsumption gap}
\begin{equation}
\Delta_p \;=\; \max\!\big(R^2_{\text{N},p},\,R^2_{\text{E},p}\big) \;-\; R^2_{\text{B},p},
\label{eq:subsume}
\end{equation}
the advantage the better graph encoder holds over the language model on that property. We find
$\Delta_p<0$ for \textbf{all ten} descriptors, including ring count ($-0.095$) and aromatic
ring count ($-0.127$), where the graph encoders would be expected to hold an advantage.

\begin{table}[t]\centering\footnotesize
\caption{The language model (BERT) is best on every descriptor. Held-out linear-probe $R^2$ for ten RDKit descriptors \citep{rdkit}, mean over the 11 datasets. Column names follow Figure~\ref{fig:probe}; TPSA follows \citet{ertl2000tpsa} and MolLogP \citet{wildman1999logp}.}\label{tab:probe}
\setlength{\tabcolsep}{3pt}\begin{tabular}{lcccccccccc}\toprule
Modality & \shortstack{Mol\\Weight} & TPSA & \shortstack{Mol\\LogP} & \shortstack{H\\Donors} & \shortstack{H\\Acceptors} & \shortstack{Rot\\Bonds} & \shortstack{Ring\\Count} & \shortstack{Arom\\Rings} & \shortstack{Frac\\CSP3} & \shortstack{Heavy\\Atoms}\\\midrule
Node (N) & 0.879 & 0.586 & 0.346 & 0.371 & 0.567 & 0.658 & 0.790 & 0.783 & 0.926 & 0.906\\
Edge (E) & 0.184 & 0.202 & 0.136 & 0.137 & 0.136 & 0.351 & 0.330 & 0.585 & 0.907 & 0.177\\
BERT (B) & \textbf{0.933} & \textbf{0.914} & \textbf{0.881} & \textbf{0.882} & \textbf{0.893} & \textbf{0.864} & \textbf{0.885} & \textbf{0.909} & \textbf{0.935} & \textbf{0.942}\\
\bottomrule\end{tabular}\end{table}

\section{Information Estimates: Definitions and Full Numbers}
\label{app:info}
Throughout, the two sources are the language model ($\rva$, 384 dimensions) and the concatenated
node and edge encoders ($\rvb$, 1024 dimensions), the target is the label $\ry$, and all estimates use
the frozen-feature protocol (one fixed split; Section~\ref{sec:setup}). Each source is passed through the same affine-free LayerNorm
the fusion head sees. Classification labels are encoded as in Appendix~\ref{app:data}: untested
entries are masked. All quantities are in nats and, on multi-task datasets, averaged first within
each task and then across tasks.

\subsection{Usable information}
\label{app:vinfo}
For each dataset we train one predictor per input configuration, $[\rva;\mathbf{0}]$,
$[\mathbf{0};\rvb]$ and $[\rva;\rvb]$, from the model class $\gV$, and compare its held-out loss
with that of the training prior (equation~\ref{eq:vinfo}). $\gV$ is the fusion head's MLP
($[256,64]$, ReLU, dropout $0.2$; Adam, learning rate $10^{-3}$, weight decay $10^{-4}$, batch 128), fit
on the training split for at most 300 epochs with early stopping on validation loss (patience 20,
best weights restored). The loss is masked binary cross-entropy for classification and, for
regression, the Gaussian negative log-likelihood of targets standardised with training statistics,
with the predictive standard deviation set to the predictor's validation RMSE. The prior is the
training prevalence of each task, or $\mathcal{N}(0,1)$ on the standardised target. Per-molecule
test losses are averaged over five training seeds before any difference is taken. Intervals are
95\% percentile bootstrap intervals \citep{efron1979} over test molecules (1000 resamples), with the same resample
applied to every configuration so that differences are paired. The linear class
replaces the MLP with a single linear layer and is otherwise identical.

Table~\ref{tab:vinfo} gives the full numbers behind Figure~\ref{fig:vinfo}. The synergy ceiling
$S_{\max}$ of equation~\ref{eq:smax} equals $I(\rvb;\ry\mid\rva)$ whenever $I(\rva;\ry)\ge I(\rvb;\ry)$, which
is the case on every dataset except ToxCast.

\begin{table}[t]\centering\footnotesize
\caption{Usable information \citep{vinfo} in nats (MLP model class, 5 training seeds; task-averaged), $\rva$ = language
model, $\rvb$ = node + edge encoders. Tasks: tasks with a positive and a negative in the test split and a
positive in training (ToxCast: 613 of 617); $n_{\text{test}}$: test molecules. $H(\ry)$: held-out loss of the training prior. Brackets: 95\%
bootstrap interval over test molecules; bold where it excludes zero. $S_{\max}^{95}$: upper end of
the interval of the synergy ceiling (equation~\ref{eq:smax}). Last column: the linear model class.
Negative values are genuine held-out estimates.}\label{tab:vinfo}
\setlength{\tabcolsep}{3.5pt}
\begin{tabular}{lrrccccccc}\toprule
 & & & & & & & & & linear\\
Dataset & tasks & $n_{\text{test}}$ & $H(\ry)$ & $I(\rva;\ry)$ & $I(\rvb;\ry)$ & $I(\rva,\rvb;\ry)$ &
$I(\rvb;\ry\mid\rva)$ [95\% CI] & $S_{\max}^{95}$ & $I(\rvb;\ry\mid\rva)$\\\midrule
BACE & 1 & 152 & 0.684 & 0.248 & 0.080 & 0.212 & $-$0.036 [$-$0.056, $-$0.015] & $-$0.015 & 0.009\\
BBBP & 1 & 199 & 0.605 & 0.294 & 0.185 & 0.268 & $-$0.025 [$-$0.050, $-$0.004] & $-$0.004 & $-$0.015\\
ClinTox & 2 & 149 & 0.176 & $-$0.002 & $-$0.016 & $-$0.011 & $-$0.008 [$-$0.019, 0.004] & 0.002 & 0.021\\
HIV & 1 & 4112 & 0.137 & 0.028 & 0.015 & 0.029 & 0.001 [$-$0.002, 0.003] & 0.003 & 0.001\\
MUV & 17 & 9310 & 0.019 & 0.000 & 0.000 & 0.001 & \textbf{0.001 [0.001, 0.002]} & 0.001 & 0.000\\
SIDER & 27 & 144 & 0.509 & 0.007 & $-$0.002 & 0.001 & $-$0.006 [$-$0.014, 0.000] & $-$0.001 & $-$0.002\\
Tox21 & 12 & 783 & 0.301 & 0.048 & 0.026 & 0.049 & 0.002 [$-$0.003, 0.006] & 0.006 & 0.015\\
ToxCast & 613 & 859 & 0.426 & 0.016 & 0.021 & 0.027 & \textbf{0.012 [0.003, 0.020]} & 0.015 & 0.012\\
\midrule
ESOL & 1 & 113 & 1.548 & 0.968 & 0.502 & 1.002 & 0.034 [$-$0.100, 0.160] & 0.160 & 0.015\\
FreeSolv & 1 & 65 & 1.851 & 0.417 & 0.330 & 0.541 & \textbf{0.124 [0.076, 0.187]} & 0.180 & 0.277\\
Lipophilicity & 1 & 420 & 1.344 & 0.419 & 0.068 & 0.409 & $-$0.010 [$-$0.037, 0.019] & 0.019 & $-$0.012\\
\bottomrule\end{tabular}\end{table}

\subsection{BROJA decomposition}
\label{app:broja}
BROJA \citep{broja} needs a finite target, so each classification task is decomposed separately and
regression targets are cut into four bins at training quartiles. We keep tasks with at least five
positives and five negatives in the test split and twenty positives in the training split, at most
15 per dataset (those with the most test positives), and average the results. We use both
estimators of \citet{pidliang}, re-implemented from their reference code. \emph{Batch} trains a
neural alignment model with Sinkhorn projection \citep{cuturi2013sinkhorn} on the raw embeddings, with MLP discriminators
estimating $p(\ry\mid\cdot)$ (training rows capped at 10{,}000 for tractability; evaluation on the full
test split). It is averaged over three seeds and compared against one run with permuted labels.
\emph{CVX} L2-normalises each source, projects it to five principal components and clusters it with
$k$-means \citep{lloyd1982kmeans} with $k=\min\{20,\max\{4,\mathrm{round}(N^{1/3})\}\}$, where $N$ is the number of molecules, and solves the BROJA convex program on
the resulting discrete joint distribution (pooled over splits; CVXPY with CLARABEL). Its null is the
mean over ten label permutations. Table~\ref{tab:broja} gives the full numbers behind
Figure~\ref{fig:broja}. CVX's null is larger than Batch's (up to $0.074$ nats) because clustering
with few molecules per cell inflates every plug-in estimate, which is why we lead with Batch.

\begin{table}[t]\centering\footnotesize
\caption{BROJA decomposition \citep{broja} in nats (task-averaged), $\rva$ = language model, $\rvb$ = graph encoders,
with the two estimators of \citet{pidliang}. \emph{Batch}: neural estimator on the raw embeddings,
mean of 3 seeds, with a label-permutation null. \emph{CVX}: exact convex program after PCA to 5
dimensions and $k$-means clustering, with the mean of 10 permutation nulls. Classification: one
decomposition per task (at most 15 tasks with $\ge5$ test positives); regression targets are cut at
training quartiles. Bold: graph-unique information above $0.05$ nats.}\label{tab:broja}
\setlength{\tabcolsep}{3.5pt}
\begin{tabular}{lrcccccc@{\hspace{10pt}}ccc}\toprule
 & & \multicolumn{6}{c}{Batch} & \multicolumn{3}{c}{CVX}\\
\cmidrule(lr){3-8}\cmidrule(lr){9-11}
Dataset & tasks & $R$ & $U_{\rva}$ & $U_{\rvb}$ & $S$ & null & $S-$null & $S$ & null & $S-$null\\\midrule
BACE & 1 & 0.120 & 0.133 & 0.013 & $-$0.019 & 0.010 & $-$0.030 & 0.085 & 0.023 & 0.062\\
BBBP & 1 & 0.167 & 0.149 & 0.009 & $-$0.003 & $-$0.002 & $-$0.001 & 0.041 & 0.025 & 0.016\\
ClinTox & 2 & 0.017 & 0.030 & 0.000 & 0.016 & $-$0.002 & 0.017 & 0.033 & 0.023 & 0.010\\
HIV & 1 & 0.013 & 0.009 & 0.003 & 0.000 & $-$0.006 & 0.007 & 0.010 & 0.003 & 0.007\\
MUV & 4 & 0.001 & 0.003 & 0.000 & $-$0.001 & $-$0.002 & 0.001 & 0.003 & 0.003 & 0.000\\
SIDER & 15 & 0.013 & 0.020 & 0.005 & $-$0.003 & 0.000 & $-$0.002 & 0.031 & 0.026 & 0.005\\
Tox21 & 12 & 0.043 & 0.022 & 0.003 & 0.014 & 0.001 & 0.013 & 0.019 & 0.013 & 0.006\\
ToxCast & 15 & 0.061 & 0.023 & 0.006 & 0.019 & 0.008 & 0.011 & 0.027 & 0.014 & 0.012\\
\midrule
ESOL & 1 & 0.444 & 0.257 & \textbf{0.070} & $-$0.010 & 0.005 & $-$0.015 & 0.144 & 0.065 & 0.079\\
FreeSolv & 1 & 0.222 & 0.202 & \textbf{0.311} & $-$0.017 & $-$0.029 & 0.012 & 0.160 & 0.074 & 0.085\\
Lipophilicity & 1 & 0.091 & 0.322 & 0.020 & $-$0.016 & $-$0.002 & $-$0.014 & 0.116 & 0.063 & 0.052\\
\bottomrule\end{tabular}\end{table}

\subsection{Positive control}
\label{app:posctrl}
\begin{figure}[t]\centering
\includegraphics[width=\linewidth]{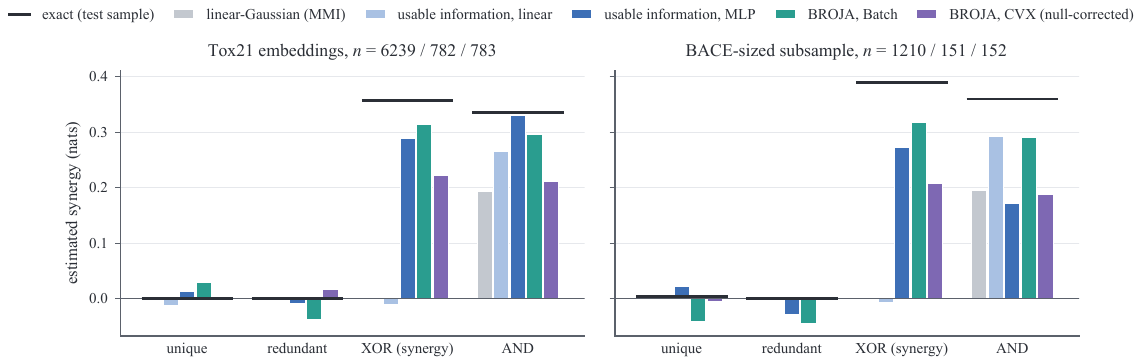}
\caption{Nonlinear estimators recover planted synergy at both sample sizes; the linear-Gaussian
estimator \citep{barrettpid} does not. Estimated synergy for labels planted on the real Tox21 embeddings (left: full
split; right: BACE-sized subsample), with the exact value on the test sample as a black line over
each group.}
\label{fig:posctrl}
\end{figure}

The control uses the real Tox21 embeddings, re-split at random rather than by scaffold. It
asks what an estimator can detect, so the planted signals must have the same distribution in
training and test; under the fixed scaffold split of the auxiliary studies the planted signal $a$ has prevalence $0.50$ in training
but $0.11$ in test, which would invalidate the nominal ground truth. With $a=\mathbb{1}[\mathrm{PC}_1(\rva)>\text{median}]$
and $b=\mathbb{1}[\mathrm{PC}_1(\rvb')>\text{median}]$ ($\mathbb{1}[\cdot]$ is the indicator; the first principal component $\mathrm{PC}_1$ and the median
are fit on the training split), the four planted structures are:
\begin{itemize}
\item \emph{unique}: $\ry=a$, with $\rvb'$ the graph embeddings with rows permuted;
\item \emph{redundant}: $\ry=a$, with $\rvb'$ a random linear map of $\rva$;
\item \emph{synergy}: $\ry=a\oplus b$, with $\rvb'$ the graph embeddings with rows permuted;
\item \emph{AND}: $\ry=a\wedge b$, with no label noise.
\end{itemize}
In the first three, labels are flipped with probability $0.1$, so the planted information is
$\ln 2-h(0.1)=0.368$ nats, with $h$ the binary entropy. The \emph{exact} column is the exact decomposition of the realised discrete
$(a,b,\ry)$ on the test sample, so it differs slightly from the nominal value. Figure~\ref{fig:posctrl}
shows the full-size split of Table~\ref{tab:posctrl} together with a BACE-sized subsample
($1210/151/152$). For the linear-Gaussian estimator the AND label is partly visible, because AND of
two thresholds is correlated with each of them, but pure synergy is not visible at all.

\subsection{Linear-Gaussian reference}
\label{app:pid}
\begin{figure}[t]\centering
\includegraphics[width=0.55\linewidth]{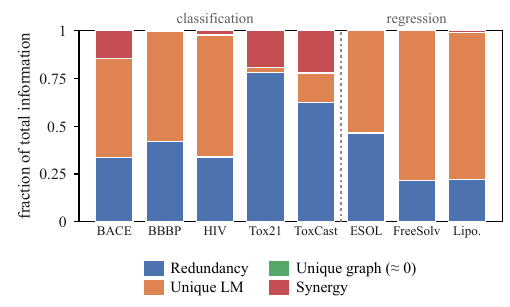}
\caption{Linear-Gaussian reference decomposition \citep{barrettpid} per dataset, as fractions of the total:
redundancy, information unique to the language model ($\rva$), information unique to the graph
encoders ($\rvb$), and synergy. ClinTox, SIDER and MUV are degenerate under this estimator and are
omitted. The near-zero graph-unique fractions are partly definitional (see text); the BROJA
decomposition of Figure~\ref{fig:broja} estimates uniqueness directly.}
\label{fig:pid}
\end{figure}

For reference, and for comparison with the closed-form treatment common in the literature,
Table~\ref{tab:pid} and Figure~\ref{fig:pid} report the linear-Gaussian decomposition of
\citet{barrettpid}. It is blind to nonlinear synergy (Table~\ref{tab:posctrl}), so we do not rest any
claim on it; it agrees with the nonlinear estimates that synergy is small, but not on where the
graph adds information.

\paragraph{Estimator.}
For a source $\rvx$ and a scalar target $\ry$ we fit a ridge readout on the training set (ridge penalty selected on the validation set) and
take its coefficient of determination $R^2_{\rvx}$ on the held-out test split. Under a joint
Gaussian model the mutual information of the optimal linear predictor is
$-\tfrac{1}{2}\ln(1-R^2)$, so we set
\begin{equation}
\begin{aligned}
\widehat{I}(\rvx;\ry) &\;=\; -\tfrac{1}{2}\ln\!\big(1-\mathrm{clip}(R^2_{\rvx})\big),\\[2pt]
\mathrm{clip}(r) &\;=\; \min\!\big(\max(r,0),\,0.999\big).
\end{aligned}
\label{eq:mi-est}
\end{equation}
Here $\mathrm{clip}$ maps $R^2$ into $[0,0.999]$, keeping the logarithm finite and non-negative. The
four terms then follow the Gaussian minimum-mutual-information (MMI) convention \citep{barrettpid},
namely redundancy $R$, the information $U_{\rva}$ and $U_{\rvb}$ unique to source $\rva$ and to source $\rvb$
respectively, and synergy $S$:
\begin{equation}
\begin{aligned}
R   &= \min\!\big(\widehat{I}(\rva;\ry),\,\widehat{I}(\rvb;\ry)\big),\\
U_{\rva} &= \widehat{I}(\rva;\ry)-R, \qquad U_{\rvb} = \widehat{I}(\rvb;\ry)-R,\\
S   &= \max\!\big(0,\;\widehat{I}(\rva,\rvb;\ry)-\widehat{I}(\rva;\ry)-\widehat{I}(\rvb;\ry)+R\big).
\end{aligned}
\label{eq:atoms}
\end{equation}

\paragraph{Clipping and its direction of bias.}
Equations~\plaineqref{eq:mi-est} and~\plaineqref{eq:atoms} contain two clips.

First, $\mathrm{clip}(\cdot)$ floors $R^2$ at zero. A negative held-out $R^2$ means the readout does
worse than predicting the mean (there is no linearly decodable information), and we record
$\widehat{I}=0$ rather than a negative quantity. This is why ClinTox, SIDER and MUV come out at
exactly zero rather than at small negative values, and why we treat them as degenerate and omit
their ratios.

Second, and more consequentially, $S$ is floored at zero. Because the estimator is linear,
$\widehat{I}(\rva,\rvb;\ry)$ can fall \emph{below} $\widehat{I}(\rva;\ry)$ (on ESOL it does, $0.825$ against
$0.864$), which is impossible in principle and reflects a held-out linear fit degrading as 1024
dimensions are appended. The raw synergy there is negative ($\approx-0.039$); we report it as
$0$. Clipping can only \emph{raise} the reported synergy above the raw estimate, never lower it,
so the reported synergy is conservative.

Separately, the MMI convention assigns zero unique information to the
weaker source by construction, so the near-zero $U_{\rvb}$ of the graph modalities is partly
definitional. We therefore rest on $S$ and on the near-equality $\widehat{I}(\rva,\rvb;\ry)\approx
\widehat{I}(\rva;\ry)$, neither of which is an artefact of that convention.

Synergy averages $0.074$ of the total. Its \emph{share} is larger on Tox21 ($0.19$) and ToxCast
($0.22$), but these are large fractions of small quantities: in absolute terms synergy is
$0.014$ and $0.042$ nats respectively, and never exceeds $0.05$ nats on any dataset. On ESOL,
where $0.86$ nats are available, the synergistic share is zero.

\begin{table}[t]\centering\small
\caption{Linear-Gaussian reference decomposition \citep{barrettpid}, for comparison with Tables~\ref{tab:vinfo}
and~\ref{tab:broja}. $\rva$ = language model, $\rvb$ = graph encoders. Information in nats; synergy as a
fraction of $I(\rva,\rvb;\ry)$. Synergy is at most $0.05$ nats in absolute terms, and
$I(\rva,\rvb;\ry)\approx I(\rva;\ry)$; ClinTox, SIDER and MUV are degenerate under this estimator.}\label{tab:pid}
\begin{tabular}{lcccc}\toprule
Dataset & $I(\rva;\ry)$ & $I(\rvb;\ry)$ & $I(\rva,\rvb;\ry)$ & Synergy share\\\midrule
BACE & 0.191 & 0.075 & 0.224 & 0.148\\
BBBP & 0.355 & 0.150 & 0.356 & 0.004\\
ClinTox & 0.000 & 0.000 & 0.000 & --\\
HIV & 0.047 & 0.016 & 0.048 & 0.023\\
MUV & 0.000 & 0.000 & 0.000 & --\\
SIDER & 0.000 & 0.000 & 0.000 & --\\
Tox21 & 0.061 & 0.058 & 0.075 & 0.191\\
ToxCast & 0.147 & 0.118 & 0.188 & 0.221\\
ESOL & 0.864 & 0.401 & 0.825 & 0.000\\
FreeSolv & 0.330 & 0.071 & 0.316 & 0.000\\
Lipophilicity & 0.381 & 0.085 & 0.384 & 0.009\\
\bottomrule\end{tabular}\end{table}

\section{Representational Overlap}
\label{app:cka}

\begin{figure}[t]\centering
\includegraphics[width=0.42\textwidth]{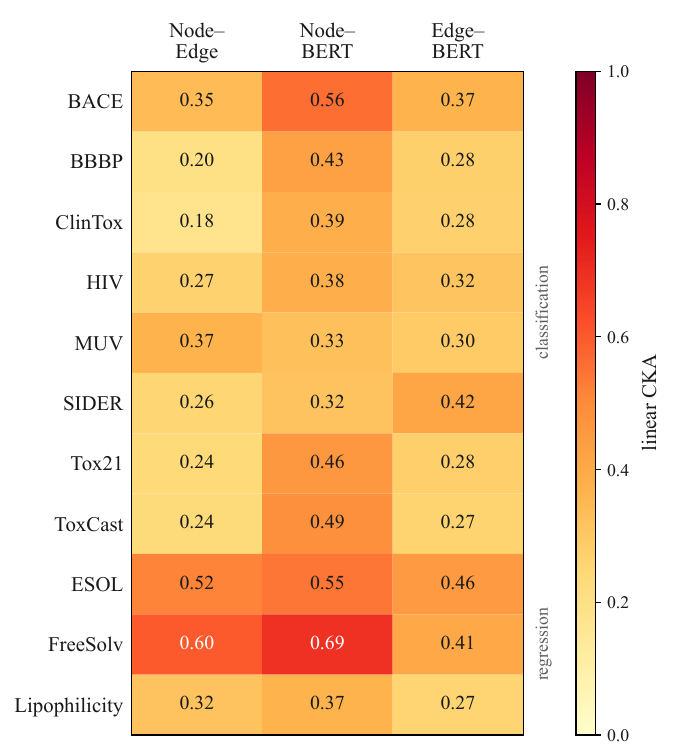}\hfill
\includegraphics[width=0.5\textwidth]{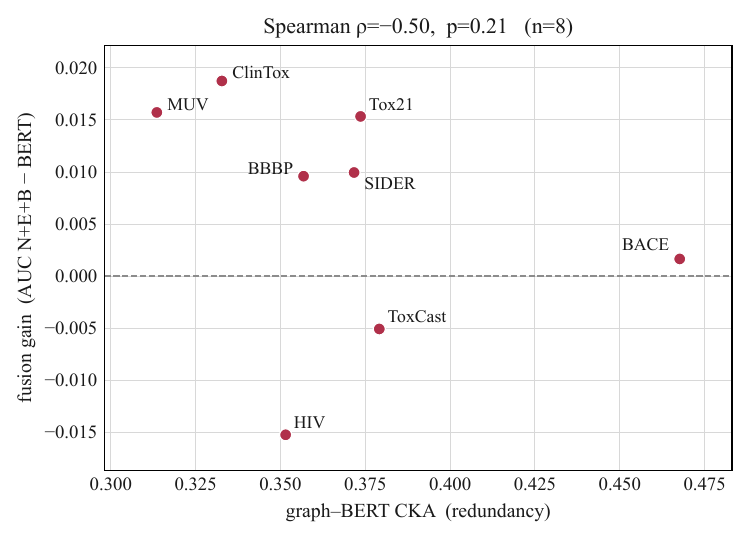}
\caption{Left: linear CKA \citep{cka} between frozen modality embeddings. Right: inter-modal similarity
does not predict how much fusion helps (Spearman $\rho=-0.50$, $p=0.21$).}
\label{fig:cka}
\end{figure}

\paragraph{Centred kernel alignment.}
For two column-centred embedding matrices $\mX$ and $\mY$ over the same molecules we use the linear
CKA of \citet{cka},
\begin{equation}
\mathrm{CKA}(\mX,\mY)\;=\;\frac{\lVert \mY^{\!\top} \mX\rVert_F^{2}}
{\lVert \mX^{\!\top} \mX\rVert_F\,\lVert \mY^{\!\top} \mY\rVert_F}\;\in[0,1],
\label{eq:cka}
\end{equation}
where $\lVert\cdot\rVert_F$ denotes the Frobenius norm. It is
computed on the test split, with each modality first passed through the same affine-free
LayerNorm the model sees. Figure~\ref{fig:cka} (left) reports it between the frozen modality
embeddings. We summarise graph-to-language similarity as the mean of the Node--BERT and
Edge--BERT columns; it ranges from $0.31$ (MUV) to $0.55$ (FreeSolv), while the individual
columns span $0.20$ to $0.69$. On either reading the representations are \emph{not}
geometrically interchangeable, even though they carry nearly the same label information.

Figure~\ref{fig:cka} (right) shows that inter-modal similarity measured before training does not
predict the fusion gain, the ROC-AUC of N+E+B minus that
of B in the main ablation (Spearman $\rho=-0.50$, $p=0.21$ on the eight classification datasets).

\section{Missing-Modality Robustness}
\label{app:missing}
Table~\ref{tab:missing} reports the cost of removing each modality at inference time, for the
plain concatenation head and for the head trained with modality dropout. Removing the edge
encoder costs $0.003$ ROC-AUC (it is nearly inert), and removing the node encoder costs
$0.042$, while removing the language model costs $0.110$. Modality dropout roughly halves the
cost of losing the language model ($0.110\!\to\!0.065$), which is where its practical value
lies.

MUV is the one dataset that inverts this pattern: removing the language model \emph{improves}
ROC-AUC there. This does \emph{not} indicate that the graph modalities carry the signal on MUV (the main ablation says the opposite, the language model
alone reaching $0.7497$ there against $0.7015$ for the node encoder and $0.6913$ for the
edge), and MUV is also one of the datasets on which the linear-Gaussian decomposition is
degenerate. Under the frozen-feature protocol of this table the language model is unusually weak
on MUV, and the inversion reflects that protocol.

\begin{table}[t]\centering\small
\caption{The edge encoder is nearly inert, and modality dropout roughly halves the cost of losing the language model. Mean ROC-AUC loss over the eight classification datasets when one modality is zeroed at test time (frozen-feature protocol); a negative value is a gain.}\label{tab:missing}
\begin{tabular}{lcc}\toprule
\shortstack{Dropped\\modality} & N+E+B & \shortstack{N+E+B\\(mod.\ dropout)}\\\midrule
Node & 0.042 & 0.006\\
Edge & 0.003 & $-$0.005\\
BERT & 0.110 & 0.065\\
\bottomrule\end{tabular}\end{table}

\section{Three-Dimensional Modality}
\label{app:3d}
Conformers are generated in RDKit \citep{rdkit} with ETKDG (experimental-torsion distance geometry,
version 3, fixed random seed; \citealt{riniker2015etkdg,wang2020etkdgv3}) followed by relaxation with
the MMFF force field \citep{halgren1996mmff}; every molecule in the four datasets used produced a valid conformer. Each
conformer is summarised by 204 descriptors: ten scalar shape indices (the normalised principal-moment
ratios NPR1 and NPR2 of \citealt{sauer2003npr}, asphericity,
eccentricity, inertial shape factor, radius of gyration, spherocity, and the three principal
moments of inertia), the 80-dimensional 3D autocorrelation, and the 114-dimensional WHIM (weighted holistic invariant
molecular) descriptor \citep{todeschini1997whim}. Features are standardised per dimension on the training split. Because these are
descriptors of \emph{global} shape, they capture solvation-relevant geometry rather than the
local pocket geometry that governs binding, which is our reading of the BACE result.

The 3D ablations use the frozen-feature protocol (one fixed split), with 20 head seeds on ESOL,
FreeSolv and BACE and 5 on Lipophilicity. Their absolute values therefore differ from the main ablation (on FreeSolv by up to
$0.30$ RMSE); comparisons within the 3D table are like for like.

Table~\ref{tab:3d_info} views geometry through the criterion. Its left half gives the held-out
usable information that the descriptors add to the language model and to the full model
(Appendix~\ref{app:vinfo}). Its right half gives the 3D cells of the prediction study
(Section~\ref{sec:predict}), which re-measure the gains under that study's protocol (five head
seeds) next to a prediction made from training data alone. Added to the language model, the
re-measured gains have the same direction as Table~\ref{tab:3d} on all four datasets. Added to the
full model, none is significant; the ESOL gain is positive ($p=0.054$), in line with the small
significant gain in Table~\ref{tab:3d}.

\begin{table}[t]\centering\footnotesize
\caption{Geometry through the criterion. Left: held-out usable information that the 3D descriptors
add to the language model ($\rva$ = LM) and to the full model ($\rva$ = N+E+B); MLP class, 95\% bootstrap
interval. Right: the 3D cells of the prediction study (MLP head, 5 seeds): the prediction from
training data, the measured gain (relative RMSE reduction; $\Delta$ROC-AUC for BACE) and its
one-sided $p$. The prediction misses one significant gain, FreeSolv added to the language model,
where 574 training molecules leave the MLP-class estimate too noisy.}\label{tab:3d_info}
\setlength{\tabcolsep}{3pt}
\begin{tabular}{lcc@{\hspace{10pt}}cccccc}\toprule
 & \multicolumn{2}{c}{held-out $I(\text{3D};\ry\mid\rva)$} & \multicolumn{3}{c}{$\rva$ = LM} & \multicolumn{3}{c}{$\rva$ = N+E+B}\\
\cmidrule(lr){2-3}\cmidrule(lr){4-6}\cmidrule(lr){7-9}
Dataset & $\rva$ = LM & $\rva$ = N+E+B & predicted & gain & $p$ & predicted & gain & $p$\\\midrule
ESOL & 0.062 [$-$0.113, 0.221] & $-$0.026 [$-$0.117, 0.048] & 0.071 & $+0.059$ & .015 & 0.037 & $+0.036$ & .054\\
FreeSolv & 0.020 [$-$0.038, 0.072] & 0.003 [$-$0.042, 0.036] & $-$0.049 & $+0.135$ & $<$.001 & $-$0.063 & $+0.001$ & .483\\
Lipophilicity & 0.000 [$-$0.036, 0.036] & $-$0.015 [$-$0.050, 0.017] & $-$0.026 & $-0.027$ & .909 & 0.005 & $+0.009$ & .093\\
\midrule
BACE & $-$0.031 [$-$0.069, 0.004] & $-$0.014 [$-$0.054, 0.025] & $-$0.011 & $-0.025$ & .999 & $-$0.018 & $-0.004$ & .710\\
\bottomrule\end{tabular}\end{table}

\section{Prediction Study: Protocol and Full Results}
\label{app:predict}

\paragraph{Additions.}
The 18 additions $\rva\to\rva+\rvb$ are: language model $+$ \{node, edge, node+edge, Morgan, 3D\};
Morgan $+$ \{node, edge, node+edge, language model, 3D\}; node+edge $+$ \{language model, Morgan, 3D\};
full model (N+E+B) $+$ \{Morgan, 3D\}; node $+$ \{edge, language model, Morgan\}. The four involving 3D
are evaluated on BACE, ESOL, FreeSolv and Lipophilicity, the rest on all eleven datasets (170 cells).
Morgan fingerprints use radius 2 and 2048 bits, as in Table~\ref{tab:morgan}. The study uses the
frozen-feature protocol (one fixed split).

\paragraph{Prediction.}
The head-training pool is the training plus validation split; on HIV and MUV it is capped at 8000
molecules (fixed random subset), as in the other auxiliary studies. The pool is cut into five folds.
In each fold a predictor from the class $\gV$ is fit on four fifths, early-stopped on an inner 10\%
split, and its per-molecule loss recorded on the held-out fifth. $I(\rvb;\ry\mid\rva)$, $I(\rvb;\ry)$
and $I(\rva,\rvb;\ry)$ follow from equation~\ref{eq:vinfo} with the training prior as reference. The
test split is not used. We compute the predictors for the MLP class and for a linear class.

\paragraph{Measurement.}
Fusion heads are trained on the same pool for 200 epochs (batch 64, Adam, learning rate $10^{-3}$,
weight decay $10^{-4}$, dropout $0.2$) and evaluated on the test split. The MLP head is the
$[256,64]$ concatenation head of the main ablation and the linear head is logistic or linear
regression, both over 5 seeds. The attention head re-implements the cross-modal attention variant
of the main ablation (one 512-dimensional token per modality, one four-head attention block,
mean-pooling, MLP read-out) and is trained over 3 seeds, restricted to seven input sets (N+B, E+B, N+E+B, B+M, N+E+M, B+3D and
N+E+B+3D, with M the Morgan fingerprint) to limit compute, which gives 107 cells. The gain of an addition is the
seed-paired difference from the baseline on $\rva$ alone (the same head, or for attention the MLP
head). It is measured as the change in ROC-AUC averaged over tasks, or as the relative RMSE reduction
$(\mathrm{RMSE}_{\rva}-\mathrm{RMSE}_{\rva+\rvb})/\mathrm{RMSE}_{\rva}$. ``Significantly helps'' means a
one-sided paired $t$-test over seeds with $p<0.05$.

\paragraph{Statistics.}
Correlations are Spearman's $\rho$ \citep{spearman1904}; Kendall's $\tau$ \citep{kendall1938} agrees. The within-dataset statistic is the mean of
the per-dataset Spearman correlations, tested against 10{,}000 within-dataset permutations of the
predictor. The comparison between predictors is a paired bootstrap \citep{efron1979} over cells (10{,}000
resamples). Table~\ref{tab:predict_full} gives the full results. The
linear-class criterion predicts the MLP head's gains at least as well as the MLP-class one
($\rho=0.57$ against $0.51$), consistent with the FreeSolv failure being one of estimator variance
at small sample size. The task-level correlations use per-task estimates of the criterion, and are
weakest where per-task information is smallest (MUV, about $0.001$ nats per task).

\begin{table}[t]\centering\footnotesize
\caption{Prediction study, full results. \textbf{(a)} Spearman correlation \citep{spearman1904} between each predictor
(cross-validated inside the training set) and the measured gain, by fusion head and task type
(clf: classification; reg: regression);
$^{\circ}$ marks $p\ge0.05$. The last row gives the ROC-AUC of the criterion for additions that
significantly help. \textbf{(b)} Paired bootstrap over cells (10{,}000 resamples; \citealt{efron1979}) of the difference in
Spearman correlation between the criterion and each naive predictor; one-sided $p$.
\textbf{(c)} Task level: correlation across (task, modality addition) cells inside the multi-task
datasets, with the criterion estimated per task, for the MLP head with the MLP-class criterion and
the linear head with the linear-class criterion.}\label{tab:predict_full}
\setlength{\tabcolsep}{3.5pt}
\textbf{(a)}\par\smallskip
\begin{tabular}{lccccccccc}\toprule
 & \multicolumn{3}{c}{MLP head} & \multicolumn{3}{c}{Linear head} & \multicolumn{3}{c}{Attention head}\\
\cmidrule(lr){2-4}\cmidrule(lr){5-7}\cmidrule(lr){8-10}
Predictor & clf & reg & all & clf & reg & all & clf & reg & all\\\midrule
$I(\rvb;\ry\mid\rva)$, MLP class & 0.43 & 0.65 & 0.51 & 0.53 & 0.46 & 0.44 & 0.31 & 0.68 & 0.50\\
$I(\rvb;\ry\mid\rva)$, linear class & 0.49 & 0.68 & 0.57 & 0.56 & 0.43 & 0.45 & 0.39 & 0.60 & 0.38\\
$I(\rvb;\ry)$, MLP class & 0.29 & 0.44 & 0.34 & 0.36 & 0.21$^{\circ}$ & 0.27 & 0.28 & 0.57 & 0.17$^{\circ}$\\
$I(\rva,\rvb;\ry)$, MLP class & 0.16$^{\circ}$ & 0.28 & 0.26 & 0.23 & 0.24$^{\circ}$ & 0.26 & 0.21$^{\circ}$ & 0.14$^{\circ}$ & $-$0.03$^{\circ}$\\
\midrule cells & 116 & 54 & 170 & 116 & 54 & 170 & 74 & 33 & 107\\
ROC-AUC, criterion & 0.69 & 0.76 & 0.72 & 0.67 & 0.67 & 0.63 & 0.76 & 0.92 & 0.83\\
\bottomrule\end{tabular}

\bigskip
\begin{minipage}[t]{0.56\linewidth}\centering
\textbf{(b)}\par\smallskip
\begin{tabular}{llccc}\toprule
Head & criterion minus & $\Delta\rho$ & 95\% CI & $p$\\\midrule
MLP & $I(\rvb;\ry)$ & $+0.17$ & [0.01, 0.35] & .020\\
MLP & $I(\rva,\rvb;\ry)$ & $+0.25$ & [0.07, 0.44] & .003\\
linear & $I(\rvb;\ry)$ & $+0.18$ & [0.02, 0.34] & .016\\
linear & $I(\rva,\rvb;\ry)$ & $+0.19$ & [0.00, 0.37] & .028\\
attention & $I(\rvb;\ry)$ & $+0.32$ & [0.13, 0.52] & $<$.001\\
attention & $I(\rva,\rvb;\ry)$ & $+0.53$ & [0.29, 0.76] & $<$.001\\
\bottomrule\end{tabular}
\end{minipage}\hfill
\begin{minipage}[t]{0.40\linewidth}\centering
\textbf{(c)}\par\smallskip
\begin{tabular}{lrcc}\toprule
 & & MLP head, & linear head,\\
Dataset & cells & MLP class & linear class\\\midrule
Tox21 & 168 & 0.53 & 0.38\\
ClinTox & 28 & 0.63 & 0.17$^{\circ}$\\
SIDER & 378 & 0.17 & 0.15\\
ToxCast & 8582 & 0.18 & 0.25\\
MUV & 238 & 0.02$^{\circ}$ & 0.23\\
\bottomrule\end{tabular}
\end{minipage}
\end{table}

\section{Attention Baselines: Protocol and Full Results}
\label{app:attention}

\paragraph{Protocol.}
All heads in this comparison use the input of the full model: the frozen node, edge and language-model
features of the frozen-feature protocol (one fixed split). The pool, training schedule and evaluation are those of the prediction
study (Appendix~\ref{app:predict}): training plus validation split, capped at 8000 molecules on HIV and
MUV; 200 epochs, batch 64, Adam with learning rate $10^{-3}$, weight decay $10^{-4}$, dropout $0.2$; a
single evaluation on the test split. Every head is trained with the same three seeds, and comparisons
are paired by seed. Under this protocol the concatenation and attention heads are the MLP and attention
heads of Section~\ref{sec:predict}, restricted to these seeds.

\paragraph{Heads.}
\emph{Concatenation} is the $[256,64]$ MLP head of the main ablation. \emph{Attention} is the cross-modal
attention variant of the main ablation: each modality is projected to a 512-dimensional token (linear
map and LayerNorm), one four-head attention block is applied, and the tokens are mean-pooled into the
same MLP read-out. \emph{Attention, $L$ blocks} stacks the attention block $L\in\{2,3\}$ times, with no residual
connections, normalisation or feed-forward layers between blocks, as in the deeper variants we tried
during development. \emph{Transformer, $L$ layers} replaces the block with $L$
standard pre-LayerNorm transformer encoder layers (512 dimensions, four heads, feed-forward width 1024,
dropout $0.2$, residual connections around attention and feed-forward;
\citealt{vaswani2017attention,xiong2020preln}), adds a learned embedding that
identifies each modality token, applies a final LayerNorm, and concatenates the three output tokens
instead of averaging them before the $[256,64]$ MLP read-out. \emph{Concatenation, parameter-matched} is a
concatenation head $[H,64]$ whose first hidden width $H$ is chosen per dataset so that its parameter
count equals that of the one-layer transformer ($H\approx2200$; 3.24M parameters, against 0.38M for the
standard concatenation head). Parameter counts in Table~\ref{tab:attention} are for Tox21; they differ
across datasets only through the number of output tasks.

\paragraph{Full results.}
Table~\ref{tab:attention_full} gives the per-dataset scores. The three-block attention head
predicts a constant on BACE, BBBP, ClinTox, HIV and MUV (ROC-AUC $0.500$), which is a failure
to train rather than overfitting. This is consistent with the known tendency of attention without
residual connections to make token representations collapse towards one another when it is
applied repeatedly \citep{dong2021rank}.

\begin{table}[t]\centering\footnotesize
\caption{Per-dataset results behind Table~\ref{tab:attention} (mean over 3 seeds; ROC-AUC for the
first eight datasets, RMSE for the last three; best per row in bold). Concat: concatenation;
matched: parameter-matched; Attn-$L$: attention with $L$ blocks; TF-$L$: transformer \citep{vaswani2017attention,xiong2020preln} with $L$ layers.}\label{tab:attention_full}
\setlength{\tabcolsep}{3.5pt}
\begin{tabular}{lccccccc}\toprule
Dataset & Concat & Concat (matched) & Attn-1 & Attn-2 & Attn-3 & TF-1 & TF-2\\\midrule
BACE & \textbf{0.8410} & 0.8292 & 0.8291 & 0.6839 & 0.5000 & 0.8318 & 0.7962\\
BBBP & \textbf{0.9089} & 0.9038 & 0.8887 & 0.7527 & 0.5000 & 0.8703 & 0.8750\\
ClinTox & 0.7905 & \textbf{0.7980} & 0.7346 & 0.5717 & 0.5000 & 0.7022 & 0.6710\\
HIV & 0.7724 & \textbf{0.7800} & 0.7528 & 0.5633 & 0.5000 & 0.7639 & 0.7391\\
MUV & \textbf{0.6025} & 0.5760 & 0.5566 & 0.5947 & 0.5000 & 0.5396 & 0.5557\\
SIDER & \textbf{0.6163} & 0.6127 & 0.5872 & 0.5951 & 0.5341 & 0.6086 & 0.5934\\
Tox21 & 0.7702 & \textbf{0.7778} & 0.7539 & 0.5900 & 0.5053 & 0.7577 & 0.7615\\
ToxCast & 0.6997 & \textbf{0.7095} & 0.6463 & 0.6068 & 0.5445 & 0.6865 & 0.6892\\
\midrule
ESOL & \textbf{0.8335} & 0.8418 & 0.8778 & 1.8434 & 2.2647 & 0.9929 & 0.9296\\
FreeSolv & \textbf{1.9403} & 1.9545 & 2.7518 & 3.5446 & 4.2691 & 2.6155 & 3.5027\\
Lipophilicity & 0.7268 & \textbf{0.7135} & 0.7738 & 1.1159 & 1.1246 & 0.7675 & 0.7905\\
\bottomrule\end{tabular}\end{table}

\end{document}